\documentclass{article}

\PassOptionsToPackage{numbers, compress, sort}{natbib}
\usepackage[preprint]{neurips_2026}

\usepackage[utf8]{inputenc}
\usepackage[T1]{fontenc}
\usepackage{hyperref}
\usepackage{url}
\usepackage{booktabs}
\usepackage{amsfonts, amsmath, amssymb, amsthm}
\usepackage{microtype}
\usepackage{xcolor}
\usepackage{graphicx}
\usepackage{array, multirow, tabularx, colortbl}
\usepackage{caption}
\usepackage{placeins}
\usepackage[capitalise, nameinlink]{cleveref}

\definecolor{accent}{HTML}{17427E}
\definecolor{tint}{HTML}{DCE8F7}
\hypersetup{colorlinks, linkcolor=accent, citecolor=accent, urlcolor=accent}
\newcommand{\fig}[1]{\includegraphics[width=\linewidth]{figs/#1.pdf}}
\newcommand{\hl}[1]{\cellcolor{tint}#1}
\crefname{appendix}{Appendix}{Appendices}
\newtheorem{proposition}{Proposition}
\newcommand{\KL}{\mathrm{KL}}
\newcommand{\E}{\mathbb{E}}
\newcommand{\codeurl}{\url{https://github.com/zedong-peng/post-training-as-input}}  

\title{How Much of Post-Training Is an Input?}

\author{
  Zedong Peng \\
  Shanghai Jiao Tong University \\
  \texttt{zedongpeng1@gmail.com}
}

\begin{document}
\raggedbottom
\maketitle
\suppressfloats[t]

\begin{abstract}
A sentence in the prompt can change a language model's output completely. Could a real post-training stage $P \to T$ also be written as an input to $P$? We measure this in distribution, as the share of the stage's KL divergence that an input $c$ closes on $T$'s own responses to held-out prompts, $R(c) = 1 - \KL(T \,\|\, P_c) / \KL(T \,\|\, P)$. On the $\text{SFT}\to\text{DPO}$ stage of OLMo~2 (1B, 32B) and T{\"u}lu~3 (8B), no text we tried closes more than $0.02$ of it on prompts from the DPO training pool: hand-written and model-written descriptions, the best of 96 searched prompts, gradient-optimized tokens, and demonstrations all fail, even where a prompt moves benchmark scores part of the way. Sixteen learned input vectors close $0.64\text{--}0.67$; at 8B they reach real DPO's AlpacaEval reward and its GSM8K and MATH-500 accuracy, and close over half of the IFEval gap. At 32B they reach its accuracy on both math benchmarks. As a control, we build stages from one known sentence. Distilling the sentence into the weights gives a stage that the sentence itself recovers at $0.75\text{--}0.90$ and that our text search, run without the sentence, recovers at $0.52\text{--}0.63$, so the measure detects a text-recoverable stage when there is one. DPO on answer pairs sampled with and without the same sentence ($2.8$k pairs, one per prompt) gives a stage that the sentence recovers at no more than $0.24$ at any strength: at this scale, a preference that fits in one sentence does not give a DPO stage that the sentence recovers.
\end{abstract}

\begin{center}
  \captionsetup{hypcap=false}
  \fig{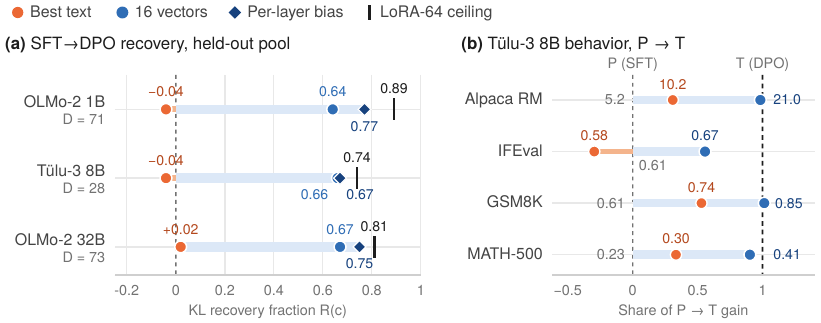}
  \captionof{figure}{\textbf{No text we tried recovers DPO in distribution; sixteen input vectors recover most of it.} (a)~KL recovery $R(c)$ on holdout prompts from the DPO training pool ($n=300$; 95\% CIs $\pm 0.01\text{--}0.03$). The 32B models run in 4-bit NF4. (b)~T{\"u}lu-3~8B scores on the complete benchmarks, placed linearly between $P$ ($0$) and $T$ ($1$), for the same best text as in (a), the searched prompt placed in the user turn, and for 16 soft vectors; values and paired intervals are in \Cref{tab:beh}.}
  \label{fig:headline}
\end{center}

\section{Introduction}
\label{sec:intro}

A few words in a system prompt can turn a terse model into a thorough explainer or change its tone completely. Practitioners correct AI agents this way every day, raising a direct question: is verbal correction the same kind of update as post-training, only cheaper?

In the standard KL-regularized reinforcement learning objective, maximizing expected reward minus $\beta\,\KL(\pi \,\|\, P)$ yields $\pi^*(y \mid x) \propto P(y \mid x)\exp(r(x,y)/\beta)$~\citep{korbak2022rlkl, rafailov2023dpo}. Conditioning $P$ on text $w$ satisfies
\begin{equation}
  P_w(y \mid x) \equiv P(y \mid x, w) = P(y \mid x)\,\exp\!\bigl(r_w(x,y)\bigr),
  \qquad r_w(x,y) = \log\frac{P(y \mid x, w)}{P(y \mid x)},
  \label{eq:prompt-rl}
\end{equation}
which holds identically for \emph{any} distribution $Q$ sharing support with $P$ at $\beta=1$ with $r = \log(Q/P)$. Because~\eqref{eq:prompt-rl} is an identity rather than a substantive equivalence, whether a real post-training stage $P \to T$ behaves like an input to $P$ is purely an empirical question. To test it at the level of output distributions rather than aggregate scores alone, we measure the \emph{KL recovery fraction} of an input $c$ to $P$,
\begin{equation}
  R(c) \;=\; 1 - \frac{\KL(T \,\|\, P_c)}{\KL(T \,\|\, P)},
  \label{eq:R}
\end{equation}
estimated on $T$'s own responses to held-out prompts. $R=1$ reproduces $T$, $R=0$ does nothing, and $R<0$ moves $P$ further from $T$.

We apply this measure to the public stage-by-stage checkpoints of OLMo~2~\citep{olmo2024olmo2} (1B, 32B) and T{\"u}lu~3~\citep{lambert2024tulu3} (8B), across a ladder of inputs that runs from natural-language prompts through learned soft prompts to LoRA adapters. Three results follow.
\begin{itemize}
  \item \textbf{No text we tried recovers $\text{SFT}\to\text{DPO}$} (\Cref{fig:headline}a, \Cref{sec:dpo}). On prompts from the DPO training pool, no text exceeds $R = 0.02$ at 1B, 8B, or 32B. On four benchmark prompt sets the largest value is $0.25$, on GSM8K at 8B, where the same texts also close about half of the accuracy gap; elsewhere a prompt can move scores without moving the distribution closer.
  \item \textbf{A few continuous input vectors recover most of it} (\Cref{fig:headline}, \Cref{sec:dpo}). Sixteen learned vectors in the system slot recover $0.64\text{--}0.67$ on the same prompts and transfer to the benchmark sets; at 8B they reach real DPO's reward and math accuracy on the complete benchmarks and close over half of the IFEval gap, and at 32B they reach its math accuracy. Most of the stage can be written as a continuous input, while every text we tried recovers about none of it.
  \item \textbf{The measure detects a text-recoverable stage when there is one} (\Cref{sec:synth}). On stages we build from one known sentence $w$, the sentence recovers $0.75\text{--}0.90$ of the stage obtained by distilling it (our text search, run without $w$, finds $0.52\text{--}0.63$), and at most $0.24$ of the stage obtained by running DPO on answer pairs sampled with and without it. At this scale ($2.8$k pairs, one per prompt), a preference that fits in one sentence does not give a DPO stage that the sentence recovers.
\end{itemize}
\Cref{sec:other} extends the ladder to an RLVR stage, where the share recovered by input vectors falls along training. Code and data: \codeurl.

\section{Measure, Ladder, and Experimental Setup}
\label{sec:setup}

\paragraph{Distributional recovery.}
For a stage $P \to T$ sharing tokenizer and chat template, we estimate $D = \KL(T \,\|\, P) = \E_{x,\, y \sim T}[\log T(y \mid x) - \log P(y \mid x)]$ in nats per response (including end-of-turn). Substituting into~\eqref{eq:R} expresses $R(c)$ as the fraction of $D$ closed by $P_c$:
\begin{equation}
  R(c) \;=\; \frac{\E_{x,\, y \sim T}[\log P_c(y \mid x) - \log P(y \mid x)]}{\E_{x,\, y \sim T}[\log T(y \mid x) - \log P(y \mid x)]}.
  \label{eq:R-est}
\end{equation}
Confidence intervals are 95\% bootstrap intervals over prompts. Forward KL is also the maximum-likelihood objective used to fit the learned inputs. We pair it with the reverse direction, $\KL(P_c \,\|\, T)$ on responses sampled from $P_c$, and with four downstream benchmarks, so that distributional and behavioral effects can be compared. \Cref{sec:synth} checks the measure on stages whose source text is known.

\paragraph{The input-to-weight ladder.}
We compare five increasingly invasive classes of intervention on $P$:
\begin{enumerate}
  \item \emph{Natural-language text ($0$ fitted parameters):} a generic system prompt (\texttt{"You are a helpful assistant."}); hand-written one-sentence and one-paragraph corrections drafted from development $(P, T)$ pairs; analogous descriptions written by Qwen3.8-27B from 16 development pairs; 96 candidate prompts generated across 6 rounds of score-guided search by Qwen3.8-27B; user-turn suffixes placing the best text at the end of the user message; and 1--8 few-shot demonstrations of $T$'s own responses (with $P$'s own responses on the same prompts as a control). The descriptions were written from T{\"u}lu-3~8B pairs and the search was run at 1B; the generic prompt, the four descriptions, and the best searched prompt in both placements are scored on every model. All prompt texts appear in \Cref{app:prompts}.
  \item \emph{Discrete gradient-optimized tokens (PEZ), at 1B:} $k \in \{16, 64\}$ vocabulary tokens in the system slot optimized by straight-through projection to the nearest L2 embedding~\citep{wen2023pez}.
  \item \emph{Continuous soft prompts:} $k = 16$ free vectors in $\mathbb{R}^{k \times d}$ replacing the system text, initialized from the generic prompt's embeddings while keeping $P$ frozen~\citep{lester2021prompt}; $k \in \{1, 64\}$ in the 1B ablation.
  \item \emph{Per-layer activation bias:} one learned vector $b_\ell \in \mathbb{R}^d$ added to the residual stream output of each layer $\ell = 1,\dots,L$ at every token position~\citep{sinii2025bias}. On OLMo-2~1B ($L=16, d=2048$), this has $32{,}768$ parameters---identical to a 16-vector soft prompt.
  \item \emph{LoRA weight adaptation (ceiling):} rank-64 LoRA~\citep{hu2022lora} on all seven attention and MLP projections; rank 1 in the 1B ablation. Because learned rungs are fitted on finite $T$-samples, rank-64 LoRA trained under the exact same data and step budget sets the empirical ceiling supported by the data.
\end{enumerate}

\paragraph{Models.}
We use OLMo~2~\citep{olmo2024olmo2} and T{\"u}lu~3~\citep{lambert2024tulu3} (Llama-3.1) because both release the checkpoint after every stage ($\text{Base}\to\text{SFT}\to\text{DPO}\to\text{RLVR}$) together with that stage's training prompt mixture. We evaluate \textbf{OLMo-2~1B} (\texttt{OLMo-2-0425-1B}: $\text{Base}\to\text{SFT}\to\text{DPO}\to\text{RLVR1}\to\text{Instruct}$, plus RLVR1 steps 200, 600, 1400, 2600), \textbf{T{\"u}lu-3~8B} (\texttt{Llama-3.1-Tulu-3-8B}: $\text{SFT}\to\text{DPO}$ and $\text{DPO}\to\text{Final}$), and \textbf{OLMo-2~32B} (\texttt{OLMo-2-0325-32B}: $\text{SFT}\to\text{DPO}$, in 4-bit NF4).

\paragraph{Sampling.}
Nothing in the pipeline selects samples. Prompts come from each stage's official training mixture: we keep single-turn prompts, remove duplicates, order them by SHA-1 hash, and take the first $3{,}000$ for fitting and the next $300$ as holdout. For OLMo-2~32B we reuse the pool built from the 1B preference mixture, not the 32B stage's own. For each prompt we draw one response from $T$ at temperature $1$ without truncation, because $R$ is a ratio of expectations under $T$. Responses are capped at $1{,}024$ tokens, which $7\text{--}14\%$ of holdout responses reach. The holdout prompts are held out from the fitting of $c$; at 1B and 8B, $T$ itself was trained on them. The out-of-distribution test is therefore the four benchmark prompt sets: \textbf{AlpacaEval}~\citep{dubois2024alpacaeval}, \textbf{IFEval}~\citep{zhou2023ifeval}, \textbf{GSM8K}~\citep{cobbe2021gsm8k}, and \textbf{MATH-500}~\citep{hendrycks2021math, lightman2024prm}. For $R$ we use a fixed subset of each ($300$, $300$, $300$, and $200$ prompts). Behavior is scored on the complete benchmarks with one sampled response per prompt: reward-model score on AlpacaEval (\texttt{Skywork-Reward-V2-Llama-3.1-8B}~\citep{liu2025skywork}), strict prompt-level accuracy on IFEval, and answer accuracy on GSM8K and MATH-500. Resampling $T$ at temperature $0.7$, top-$p$ $0.9$ on OLMo-2~1B leaves the order of the ladder unchanged on all five prompt sets, with every text negative (\Cref{tab:app-t07}).

\paragraph{Fitting.}
Every learned rung minimizes the negative log-likelihood of $T$'s responses to the $3{,}000$ fitting prompts for 2 epochs; hyperparameters are in \Cref{app:hparams}.

\section{Real DPO Stages}
\label{sec:dpo}

\subsection{The Ladder Across Scales}
\Cref{fig:headline}a and \Cref{tab:dpo-ladder} show the ladder on $\text{SFT}\to\text{DPO}$ at 1B, 8B, and 32B.

\begin{table}[t]
  \centering
  \caption{\textbf{KL recovery $R(c)$ on $\text{SFT}\to\text{DPO}$, on the stage's own holdout prompts (Pool; for 32B, the 1B stage's pool) and on four benchmark prompt sets.} $D$ is in nats per response; typical 95\% CI half-width is $\pm 0.01\text{--}0.03$. Searched text is the top candidate of the 96-prompt search run at 1B. Shaded rows mark 16 continuous input vectors.}
  \label{tab:dpo-ladder}
  \footnotesize
  \setlength{\tabcolsep}{3.8pt}
  \begin{tabular}{@{}llrrrrrr@{}}
    \toprule
    Model ($D$: Pool / Alp / GSM / IF / M) & Intervention & Params & Pool & Alpaca & GSM8K & IFEval & MATH \\
    \midrule
    \multirow{7}{*}{\shortstack[l]{OLMo-2 1B\\(71.1 / 58.4 / 11.4\\ \phantom{(}83.5 / 43.2)}}
      & Generic prompt        & 0     & $-0.10$ & $-0.18$ & $-0.39$ & $-0.13$ & $-0.08$ \\
      & 27B paragraph         & 0     & $-0.15$ & $-0.18$ & $-0.63$ & $-0.18$ & $-0.22$ \\
      & Searched text (system) & 0    & $-0.04$ & $-0.03$ & $-0.36$ & $-0.12$ & $-0.04$ \\
      & Searched text (user turn) & 0 & $-0.04$ & $-0.02$ & $+0.01$ & $-0.06$ & $-0.02$ \\
      & \hl{Soft prompt ($k{=}16$)} & \hl{32.8k} & \hl{$+0.64$} & \hl{$+0.69$} & \hl{$+0.55$} & \hl{$+0.58$} & \hl{$+0.56$} \\
      & Per-layer bias        & 32.8k & $+0.77$ & $+0.82$ & $+0.70$ & $+0.66$ & $+0.78$ \\
      & LoRA ($r{=}64$, ceil.)& 48.2M & $+0.89$ & $+0.89$ & $+0.86$ & $+0.90$ & $+0.89$ \\
    \midrule
    \multirow{7}{*}{\shortstack[l]{T{\"u}lu-3 8B\\(27.7 / 31.0 / 17.1\\ \phantom{(}32.4 / 34.3)}}
      & Generic prompt        & 0     & $-0.16$ & $-0.24$ & $-0.39$ & $-0.33$ & $-0.14$ \\
      & 27B paragraph         & 0     & $-0.20$ & $-0.23$ & $+0.25$ & $-0.27$ & $-0.11$ \\
      & Searched text (system) & 0    & $-0.15$ & $-0.22$ & $-0.38$ & $-0.31$ & $-0.21$ \\
      & Searched text (user turn) & 0 & $-0.04$ & $+0.01$ & $+0.25$ & $-0.11$ & $+0.00$ \\
      & \hl{Soft prompt ($k{=}16$)} & \hl{65.5k} & \hl{$+0.66$} & \hl{$+0.67$} & \hl{$+0.79$} & \hl{$+0.67$} & \hl{$+0.68$} \\
      & Per-layer bias        & 131k  & $+0.67$ & $+0.60$ & $+0.87$ & $+0.67$ & $+0.79$ \\
      & LoRA ($r{=}64$, ceil.)& 168M  & $+0.74$ & $+0.70$ & $+0.89$ & $+0.72$ & $+0.81$ \\
    \midrule
    \multirow{7}{*}{\shortstack[l]{OLMo-2 32B (NF4)\\(73.4 / 61.4 / 20.0\\ \phantom{(}45.9 / 91.2)}}
      & Generic prompt        & 0     & $-0.02$ & $-0.07$ & $+0.06$ & $-0.14$ & $+0.05$ \\
      & 27B paragraph         & 0     & $-0.10$ & $-0.21$ & $-0.14$ & $-0.27$ & $+0.02$ \\
      & Searched text (system) & 0    & $+0.01$ & $-0.00$ & $+0.15$ & $-0.15$ & $+0.12$ \\
      & Searched text (user turn) & 0 & $+0.02$ & $+0.04$ & $+0.10$ & $-0.05$ & $+0.08$ \\
      & \hl{Soft prompt ($k{=}16$)} & \hl{81.9k} & \hl{$+0.67$} & \hl{$+0.79$} & \hl{$+0.73$} & \hl{$+0.50$} & \hl{$+0.71$} \\
      & Per-layer bias        & 328k  & $+0.75$ & $+0.83$ & $+0.85$ & $+0.64$ & $+0.85$ \\
      & LoRA ($r{=}64$, ceil.)& 537M  & $+0.81$ & $+0.85$ & $+0.88$ & $+0.74$ & $+0.87$ \\
    \bottomrule
  \end{tabular}
\end{table}

\paragraph{Text.}
On pool prompts no text exceeds $0.02$ at any scale, and most are negative: a system prompt moves $P$ away from $T$. OLMo-2~32B follows instructions far better than 1B, yet the best text there is the prompt searched at 1B, at $0.02$. On the benchmark sets text stays at or below $0.15$ (the same searched prompt on GSM8K at 32B), with one exception: on GSM8K at 8B the 27B-written paragraph, whose LaTeX step-by-step instructions match how DPO formats math, and the searched prompt placed in the user turn both reach $0.25$. Neither exceeds $0.01$ in the other four columns.

\paragraph{Continuous inputs.}
Sixteen vectors fitted on pool prompts alone recover $0.64$, $0.66$, and $0.67$ of the stage on the holdout at 1B, 8B, and 32B, and they transfer to the benchmark sets (\Cref{tab:dpo-ladder}). Three seeds of the 1B fit, which differ in the order of the fitting data, give $0.64$, $0.65$, and $0.62$ on holdout and differ by at most $0.03$ on any benchmark set.

\paragraph{Ablation: how many parameters, and where.}
At 1B we varied the size and the placement of the learned input (\Cref{tab:ablation}). The number of vectors matters little: one already recovers $0.51$ of the stage on the holdout and sixty-four $0.69$, against $0.64$ for sixteen. Where the parameters sit matters more. A per-layer bias with the same $32.8$k parameters as sixteen vectors does better in every column, and a rank-1 LoRA with 23 times as many stays below the bias on the pool and on three of the four benchmark sets.

\begin{table}[t]
  \centering
  \caption{\textbf{Ablation on OLMo-2~1B $\text{SFT}\to\text{DPO}$: size and placement of the learned input.} $R(c)$ as in \Cref{tab:dpo-ladder}.}
  \label{tab:ablation}
  \footnotesize
  \setlength{\tabcolsep}{5pt}
  \begin{tabular}{@{}lrrrrrr@{}}
    \toprule
    Learned input & Params & Pool & Alpaca & GSM8K & IFEval & MATH \\
    \midrule
    Soft prompt ($k{=}1$)  & 2.0k  & $+0.51$ & $+0.57$ & $+0.27$ & $+0.43$ & $+0.44$ \\
    \hl{Soft prompt ($k{=}16$)} & \hl{32.8k} & \hl{$+0.64$} & \hl{$+0.69$} & \hl{$+0.55$} & \hl{$+0.58$} & \hl{$+0.56$} \\
    Soft prompt ($k{=}64$) & 131k  & $+0.69$ & $+0.74$ & $+0.61$ & $+0.65$ & $+0.63$ \\
    \midrule
    Per-layer bias         & 32.8k & $+0.77$ & $+0.82$ & $+0.70$ & $+0.66$ & $+0.78$ \\
    LoRA ($r{=}1$)         & 0.75M & $+0.64$ & $+0.61$ & $+0.60$ & $+0.69$ & $+0.62$ \\
    LoRA ($r{=}64$)        & 48.2M & $+0.89$ & $+0.89$ & $+0.86$ & $+0.90$ & $+0.89$ \\
    \bottomrule
  \end{tabular}
\end{table}

\begin{table}[t]
  \centering
  \caption{\textbf{Behavior on the complete benchmarks, $\text{SFT}\to\text{DPO}$.} One sampled response per prompt: AlpacaEval reward-model score (RM) and mean length in tokens ($805$ prompts), strict accuracy on IFEval ($541$), and accuracy on GSM8K ($1{,}319$) and MATH-500 ($500$). The last two rows of each block give the difference between 16 soft vectors and $T$, paired by prompt. \Cref{tab:app-olmo1b-beh} has the remaining rows and greedy decoding.}
  \label{tab:beh}
  \footnotesize
  \setlength{\tabcolsep}{4.2pt}
  \begin{tabular}{@{}llrrrrr@{}}
    \toprule
    Model & Condition & RM & Len. & IFEval & GSM8K & MATH \\
    \midrule
      \multirow{9}{*}{T{\"u}lu-3 8B} & $P$ (SFT) & $+5.2$ & 226 & 0.61 & 0.61 & 0.23 \\
       & $P$ + generic & $+0.3$ & 143 & 0.56 & 0.44 & 0.16 \\
       & $P$ + 27B paragraph & $+9.5$ & 429 & 0.49 & 0.73 & 0.31 \\
       & $P$ + searched text & $+10.2$ & 336 & 0.58 & 0.74 & 0.30 \\
       & \hl{$P$ + soft ($k{=}16$)} & \hl{$+21.0$} & \hl{477} & \hl{0.67} & \hl{0.85} & \hl{0.41} \\
       & $P$ + per-layer bias & $+20.9$ & 473 & 0.70 & 0.85 & 0.41 \\
       & $T$ (real DPO) & $+21.2$ & 476 & 0.72 & 0.85 & 0.43 \\
      \cmidrule(l){2-7}
       & Soft ($k{=}16$) $-$ $T$ & $-0.3$ & $+2$ & $-0.05$ & $+0.00$ & $-0.02$ \\
       & \quad 95\% CI & {\scriptsize [$-0.8$, $+0.3$]} & {\scriptsize [$-8$, $+11$]} & {\scriptsize [$-0.09$, $-0.01$]} & {\scriptsize [$-0.02$, $+0.02$]} & {\scriptsize [$-0.06$, $+0.02$]} \\
    \midrule
      \multirow{9}{*}{OLMo-2 1B} & $P$ (SFT) & $-7.2$ & 269 & 0.45 & 0.44 & 0.07 \\
       & $P$ + generic & $-8.9$ & 206 & 0.40 & 0.38 & 0.07 \\
       & $P$ + 27B paragraph & $-9.4$ & 501 & 0.34 & 0.34 & 0.03 \\
       & $P$ + searched text & $-7.6$ & 473 & 0.40 & 0.42 & 0.08 \\
       & \hl{$P$ + soft ($k{=}16$)} & \hl{$-0.9$} & \hl{510} & \hl{0.49} & \hl{0.47} & \hl{0.12} \\
       & $P$ + per-layer bias & $-0.5$ & 504 & 0.48 & 0.50 & 0.12 \\
       & $T$ (real DPO) & $+0.1$ & 507 & 0.55 & 0.55 & 0.15 \\
      \cmidrule(l){2-7}
       & Soft ($k{=}16$) $-$ $T$ & $-1.0$ & $+3$ & $-0.06$ & $-0.08$ & $-0.02$ \\
       & \quad 95\% CI & {\scriptsize [$-1.6$, $-0.4$]} & {\scriptsize [$-9$, $+17$]} & {\scriptsize [$-0.10$, $-0.02$]} & {\scriptsize [$-0.11$, $-0.05$]} & {\scriptsize [$-0.06$, $+0.01$]} \\
    \midrule
      \multirow{5}{*}{\shortstack[l]{OLMo-2 32B\\(NF4)}} & $P$ (SFT) & $+9.1$ & 291 & 0.63 & 0.76 & 0.28 \\
       & \hl{$P$ + soft ($k{=}16$)} & \hl{$+22.6$} & \hl{495} & \hl{0.68} & \hl{0.90} & \hl{0.45} \\
       & $T$ (real DPO) & $+23.7$ & 503 & 0.76 & 0.90 & 0.48 \\
      \cmidrule(l){2-7}
       & Soft ($k{=}16$) $-$ $T$ & $-1.1$ & $-7$ & $-0.08$ & $-0.00$ & $-0.03$ \\
       & \quad 95\% CI & {\scriptsize [$-1.5$, $-0.7$]} & {\scriptsize [$-15$, $+1$]} & {\scriptsize [$-0.11$, $-0.04$]} & {\scriptsize [$-0.02$, $+0.01$]} & {\scriptsize [$-0.07$, $+0.01$]} \\
    \bottomrule
  \end{tabular}
\end{table}

\paragraph{Behavior.}
\Cref{tab:beh} scores the complete benchmarks. At 8B, 16 soft vectors reach real DPO's reward, response length, and GSM8K and MATH-500 accuracy, with every paired difference inside its 95\% interval around zero, and close $0.06$ of the $0.11$ IFEval gap; the per-layer bias is inside the interval on all four. The two best texts, the 27B paragraph and the searched prompt in the user turn, raise reward and math accuracy part of the way (reward $9.5$ and $10.2$ against $T$'s $21.2$; GSM8K $0.73$ and $0.74$ against $0.85$) and leave IFEval below $P$'s $0.61$ ($0.49$ and $0.58$). Neither brings the distribution closer outside GSM8K (\Cref{tab:dpo-ladder}), and from the other side the paragraph's reverse recovery is $-0.01$ on AlpacaEval and $-0.22$ on IFEval (\Cref{app:tulu-extra}). \Cref{app:qual} shows one prompt in full: the paragraph turns a short Python example into five bolded sections with a wrong usage claim, while the soft vectors reproduce $T$'s code, variable name, and string-conversion caveat. At 1B the same two texts lengthen answers almost to $T$'s ($501$ and $473$ against $507$ tokens) and raise neither reward nor IFEval and GSM8K accuracy above $P$'s: length is easy to ask for, the rest of the stage is not. Sixteen vectors close most of the 1B reward gap but under half of the IFEval and GSM8K gaps, so at 1B the input falls short of $T$ in behavior as it does in $R$. At 32B the vectors reach $T$'s GSM8K and MATH-500 accuracy and its response length, stay $1.1$ reward points below $T$ across a gap of $14.6$, and close under half of the IFEval gap. Under greedy decoding (\Cref{tab:app-olmo1b-beh}) the 8B vectors stay within the interval of $T$ on IFEval, GSM8K, and MATH-500, and the two texts reach most of $T$'s GSM8K accuracy ($0.84$ and $0.83$ against $0.87$) with IFEval still below $P$'s.

\subsection{How Text Falls Short: Direction, Discrete Geometry, and Response Position}
\label{sec:diag}
\begin{figure}[t]
  \centering
  \fig{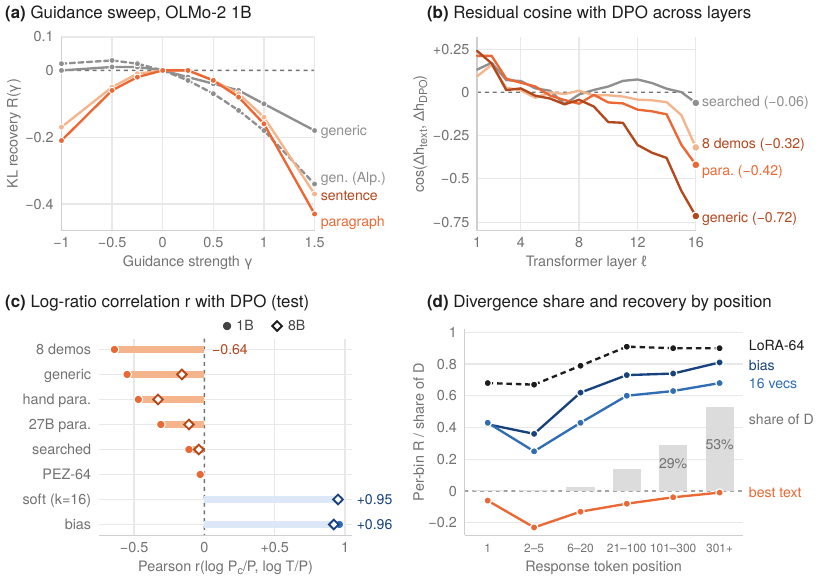}
  \caption{\textbf{No text we tried shifts $P$ along DPO's direction, in logits or in activations, and DPO acts throughout long responses.} (a)~Token-level classifier-free guidance sweep $\log P_\gamma = \mathrm{log\_softmax}((1-\gamma)\log P + \gamma\log P_w)$ on OLMo-2~1B $\text{SFT}\to\text{DPO}$ (holdout pool unless noted): every curve peaks near $\gamma=0$. (b)~Layer-by-layer cosine similarity between mean text residual shifts and DPO's shift $(h_T - h_P)$ across layers 1--16 on OLMo-2~1B. (c)~Per-response log-ratio Pearson correlation $r(\log P_c/P, \log T/P)$ across test sets ($n=1{,}100$) at 1B (circles) and 8B (diamonds). (d)~Share of total divergence $D=71.1$ nats by response token position (bars) and per-bin recovery $R$ (lines).}
  \label{fig:geometry}
\end{figure}

Diagnostics on OLMo-2~1B $\text{SFT}\to\text{DPO}$ (\Cref{fig:geometry}, \Cref{tab:diag}) vary the wording, the slot, and the strength of the text, and locate the stage along the response.

\begin{table}[t]
  \centering
  \caption{\textbf{Text exhaustion and activation-direction injection on OLMo-2~1B $\text{SFT}\to\text{DPO}$.} Top: search, turn placement, PEZ discrete tokens, and few-shot demonstrations ($T$ answers vs.\ $P$ answers on the same prompts, capped at $\le 600$ prompt+response tokens). Bottom: adding mean residual-stream shifts ($\Delta h_\ell$) directly as a per-layer bias with no text in context.}
  \label{tab:diag}
  \scriptsize
  \setlength{\tabcolsep}{3.0pt}
  \begin{tabular}{@{}lrrrrr@{}}
    \toprule
    Condition & Pool & Alpaca & GSM8K & IFEval & MATH \\
    \midrule
    Best of 96 searched (sys.\ / user)    & $-0.04 / -0.04$ & $-0.03 / -0.02$ & $-0.36 / +0.01$ & $-0.12 / -0.06$ & $-0.04 / -0.02$ \\
    PEZ discrete ($k{=}16$ / $k{=}64$)    & $-0.02 / -0.01$ & $+0.02 / +0.05$ & $-0.20 / -0.15$ & $-0.11 / -0.07$ & $-0.01 / +0.01$ \\
    1 demo ($T$ / $P$ control, $\le 600$t) & $-0.12 / -0.14$ & $-0.14 / -0.20$ & $-0.25 / -0.28$ & $-0.11 / -0.12$ & $-0.11 / -0.11$ \\
    4 demos ($T$ / $P$ control, $\le 600$t)& $-0.19 / -0.14$ & $-0.20 / -0.10$ & $-0.35 / -0.25$ & $-0.17 / -0.13$ & $-0.23 / -0.16$ \\
    8 demos ($T$ / $P$ control, $\le 600$t)& $-0.43 / -0.39$ & $-0.57 / -0.51$ & $-0.61 / -0.62$ & $-0.35 / -0.30$ & $-0.31 / -0.32$ \\
    \midrule
    Generic shift (scale 1 / 16 scales)   & $-0.06 / +0.10$ & $-0.08 / +0.12$ & $-0.08 / +0.11$ & $-0.06 / +0.10$ & $-0.07 / +0.09$ \\
    Best searched shift (16 scales)       & $+0.04$         & $+0.06$         & $+0.04$         & $+0.04$         & $+0.04$ \\
    8 $T$-demos shift (16 scales)         & $+0.05$         & $+0.08$         & $+0.02$         & $+0.05$         & $+0.02$ \\
    \hl{DPO shift $T{-}P$ (scale 1 / 16 scales)} & \hl{$+0.16 / +0.53$} & \hl{$-0.17 / +0.56$} & \hl{$-0.16 / +0.48$} & \hl{$+0.36 / +0.49$} & \hl{$+0.02 / +0.47$} \\
    Unconstrained bias ($32.8\text{k}$)   & $+0.77$         & $+0.82$         & $+0.70$         & $+0.66$         & $+0.78$ \\
    \bottomrule
  \end{tabular}
\end{table}

\paragraph{Search, placement, demonstrations, and discrete tokens.}
Across six rounds of score-guided search (96 prompts proposed by Qwen3.8-27B seeing 6 $(P,T)$ pairs and past $R$-scores), no prompt outperformed the empty system prompt (best training $R=-0.03$). Appending the best prompt to the user turn removes system-slot interference on GSM8K ($-0.36 \to +0.01$) without recovering the pool ($-0.04$). So that eight fit in the context, demonstrations are limited to prompt+response $\le 600$ tokens, which favors answers shorter than $T$'s mean of about $500$ tokens; under this cap, 1--8 demonstrations from $T$ hurt at every count ($-0.12$ to $-0.43$ on the pool) and are no better than $P$'s own responses on the same prompts (at 8B, 3 demonstrations likewise score $-0.08$ to $-0.26$ on three of four sets; \Cref{app:tulu-extra}). Projecting gradients onto discrete tokens via PEZ stalls near zero ($-0.02, -0.01$) and decodes to garbled fragments (\Cref{app:prompts}). The fitted 16-vector soft prompt has ordinary norms ($9.0\text{--}16.7$ against a vocabulary median of $9.9$), but each vector is as far from its nearest token ($8.8\text{--}15.3$) as tokens are from one another (median nearest-neighbor distance $9.0$): snapping it onto tokens destroys recovery.

\paragraph{Direction in logits and activations.}
Sweeping token-level classifier-free guidance~\citep{sanchez2023cfg} across $\gamma \in [-1, 1.5]$ (\Cref{fig:geometry}a) yields concave parabolas peaking near $\gamma=0$, at $R \le 0.05$ on all five prompt sets (\texttt{generic} peaks at negative $\gamma$, i.e., inverted). Under a local quadratic Fisher approximation derived in \Cref{app:fisher}, $\max_\gamma R(\gamma) \approx \cos^2_{\mathcal{F}}(\Delta, s)$: these texts do not overshoot DPO; their shifts have almost no component along it. \Cref{fig:geometry}c confirms this directly on held-out test responses ($n=1{,}100$): per-response log-ratio Pearson correlation with DPO is negative or near zero for every text condition ($-0.64$ to $-0.03$ at 1B; $-0.33$ to $-0.04$ at 8B), versus $+0.92$ to $+0.96$ for 16 soft vectors and bias (length-normalized per-token correlations show the same split: $-0.44\text{ to }+0.01$ vs.\ $+0.66\text{ to }+0.85$).

In residual-stream activations (\Cref{fig:geometry}b), every text's mean shift starts weakly positive at layer~1 ($+0.09\text{ to }+0.24$), crosses zero around layers 4--6, and turns negative by the final layer: $-0.72$ (generic), $-0.42$ (hand paragraph), $-0.32$ (8 demos), and $-0.06$ (best searched). Removing text from the context and injecting only its mean per-layer residual shift $\Delta h_\ell$ with 16 learned scalars reaches at most $R = 0.12$ (\Cref{tab:diag}, bottom)---and \texttt{generic} gets there by learning negative scales ($\approx -2$) on the final seven layers. By contrast, DPO's own mean shift $(h_T - h_P)$ recovers $0.53$ with just 16 scalars. Projecting $(h_T - h_P)$ onto the span of the shifts of 99 prompts explains $77\%$ of final-layer squared norm ($R=0.29\text{--}0.36$), but a null test using 99 unrelated user questions explains $79\%$ ($R=0.27\text{--}0.39$) and $P$'s top 99 principal components explain $85\%$: arbitrary context perturbs $P$'s high-variance subspace nonspecifically.

\paragraph{Where DPO lives.}
\Cref{fig:geometry}d decomposes $D$ along the response: only $4\%$ lies in the first 20 tokens, while over half ($53\%$) lies beyond token~300. Divergence is nonetheless token-sparse: the top $5\%$ of tokens by $(\log T - \log P)$ carry $62\%$ of $D$, where text recovers at most $0.03$, 16 soft vectors $0.64$, bias $0.78$, and LoRA-64 $0.97$.

\section{A Control: Stages Built from One Sentence}
\label{sec:synth}

That no text recovers real DPO could mean only that the measure cannot register a change made by text. We test this on stages whose source is one known instruction $w$. The base model $P$ is OLMo-2~1B SFT, and the target is $P_w$, the same model with $w$ as its system prompt. We use two instructions: \texttt{"Answer as briefly as possible."} (\emph{concise}) and the hand-written style paragraph of \Cref{app:prompts} (\emph{paragraph}). For each prompt in the 1B DPO pool we sample one finished response $y^+ \sim P_w(\cdot \mid x)$ and one $y^- \sim P(\cdot \mid x)$, giving $2{,}845$ and $2{,}725$ pairs, and train $P$ toward $P_w$ in three ways. The data, the rank-64 LoRA adapter, and the optimization settings (\Cref{app:hparams}) are the same for all three.
\begin{itemize}
  \item \emph{Context distillation}~\citep{snell2022context, bhargava2024baking} matches $P_w$'s whole next-token distribution along $y^+$: $\mathcal{L}_{\mathrm{Distill}}(\theta) = \E_{x,y^+}\sum_t \KL\bigl(P_w(\cdot\mid x,y^+_{<t}) \,\|\, P_\theta(\cdot\mid x,y^+_{<t})\bigr)$.
  \item \emph{SFT} fits the sampled response: $\mathcal{L}_{\mathrm{SFT}}(\theta) = \E_{x,y^+}[-\log P_\theta(y^+ \mid x)]$.
  \item \emph{DPO} at $\beta=1$~\citep{rafailov2023dpo} prefers $y^+$ to $y^-$: $\mathcal{L}_{\mathrm{DPO}}(\theta) = \E_{x,y^+,y^-}\bigl[-\log\sigma\bigl(\beta\log\tfrac{P_\theta(y^+|x)}{P(y^+|x)} - \beta\log\tfrac{P_\theta(y^-|x)}{P(y^-|x)}\bigr)\bigr]$.
\end{itemize}

\begin{proposition}[Shared optimum and initial gradient]
\label{prop:equiv}
When $P_w$ and $P$ share full support over finite responses, all three objectives at $\beta=1$ have the unique population minimizer $P_\theta^* = P_w$. Moreover $\nabla_\theta \mathcal{L}_{\mathrm{Distill}} = \nabla_\theta \mathcal{L}_{\mathrm{SFT}}$ for all $\theta$, and at initialization ($P_{\theta_0} = P$), $\nabla_\theta \mathcal{L}_{\mathrm{DPO}}(\theta_0) = \tfrac{\beta}{2}\,\nabla_\theta \mathcal{L}_{\mathrm{SFT}}(\theta_0)$.
\end{proposition}
\begin{proof}
$\mathcal{L}_{\mathrm{Distill}}$ and $\mathcal{L}_{\mathrm{SFT}}$ both equal $\E_x[\KL(P_w\|P_\theta)]$ up to a constant, by the tower property over $y^+_t \sim P_w(\cdot \mid x, y^+_{<t})$; their gradients therefore agree everywhere and the minimizer is $P_w$. For an unordered pair $\{a,b\}$ with one draw from $P_w$ (winner) and one from $P$ (loser), Bayes' rule gives $p(a \succ b \mid \{a,b\}) = \sigma\bigl(\log\tfrac{P_w(a)}{P(a)} - \log\tfrac{P_w(b)}{P(b)}\bigr)$, and properness of the logistic loss sets $P_\theta^* \propto P\,(P_w/P)^{1/\beta}$, which is $P_w$ at $\beta=1$. At $\theta_0$ the DPO margin is zero ($\sigma(0)=1/2$) and the rejected term vanishes by the score-function identity $\E_{y^- \sim P}[\nabla_\theta \log P_\theta(y^- \mid x)]|_{\theta_0} = 0$.
\end{proof}

\begin{figure}[t]
  \centering
  \fig{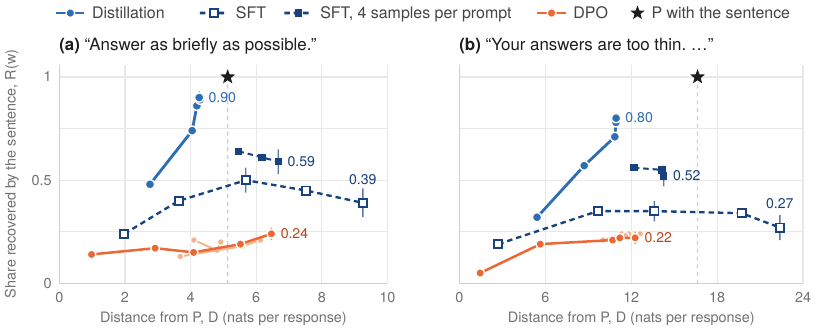}
  \caption{\textbf{Stages built from one sentence, along training (OLMo-2~1B, holdout $n=300$).} Best-strength recovery $R(w)$ against distance from $P$, $D = \KL(T \| P)$, at steps 25, 50, 100, 200 and the end of training (the two further DPO seeds and four-sample SFT from step 100). Bars are 95\% CIs. The star marks the target $P_w$.}
  \label{fig:synth}
\end{figure}

With unlimited data all three would therefore produce a stage that $w$ recovers in full. \Cref{tab:synth} and \Cref{fig:synth} show what they produce from these pairs.

\begin{table}[t]
  \centering
  \caption{\textbf{Stages built from one sentence, at the end of training (OLMo-2~1B, holdout $n=300$).} $R(w)$ is the share of the stage that the sentence recovers, as a plain system prompt and at the best guidance strength $\gamma \in \{0.25, 0.5, 0.75, 1, 1.5\}$. $R_{\text{rev}} = 1 - \KL(P_w \| T)/\KL(P_w \| P)$ on fresh responses from $P_w$ measures how far the stage moved toward the sentence's own distribution. Brackets are 95\% CIs. ``SFT, 4 samples'' averages four sampled responses per prompt. Len.\ is the median response length in tokens.}
  \label{tab:synth}
  \footnotesize
  \setlength{\tabcolsep}{3.4pt}
  \begin{tabular}{@{}llrrrrr@{}}
    \toprule
    Instruction & Objective & $D$ & $R(w)$, plain & $R(w)$, best $\gamma$ & $R_{\text{rev}}$ & Len. \\
    \midrule
    \multirow{6}{*}{\shortstack[l]{Concise\\($\KL(P_w \| P) = 5.1$)}} & Context distillation & $4.3$ & $+0.90$ & $+0.90$ {\scriptsize [$+0.87$, $+0.93$]} & $+0.88$ {\scriptsize [$+0.85$, $+0.91$]} & 112 \\
     & SFT, 4 samples & $6.7$ & $+0.59$ & $+0.59$ {\scriptsize [$+0.53$, $+0.65$]} & $+0.43$ {\scriptsize [$+0.26$, $+0.56$]} & 114 \\
     & SFT & $9.2$ & $+0.39$ & $+0.39$ {\scriptsize [$+0.32$, $+0.46$]} & $-0.25$ {\scriptsize [$-0.66$, $+0.07$]} & 109 \\
     & DPO, seed 0 & $6.5$ & $+0.11$ & $+0.24$ {\scriptsize [$+0.21$, $+0.27$]} & $-0.06$ {\scriptsize [$-0.21$, $+0.06$]} & 131 \\
     & DPO, seed 1 & $4.9$ & $-0.07$ & $+0.20$ {\scriptsize [$+0.16$, $+0.24$]} & $-0.02$ {\scriptsize [$-0.16$, $+0.08$]} & 138 \\
     & DPO, seed 2 & $6.1$ & $+0.04$ & $+0.21$ {\scriptsize [$+0.18$, $+0.24$]} & $-0.07$ {\scriptsize [$-0.22$, $+0.05$]} & 139 \\
    \midrule
    \multirow{6}{*}{\shortstack[l]{Paragraph\\($\KL(P_w \| P) = 16.6$)}} & Context distillation & $10.9$ & $+0.75$ & $+0.80$ {\scriptsize [$+0.78$, $+0.82$]} & $+0.77$ {\scriptsize [$+0.69$, $+0.83$]} & 294 \\
     & SFT, 4 samples & $14.3$ & $+0.47$ & $+0.52$ {\scriptsize [$+0.48$, $+0.57$]} & $+0.45$ {\scriptsize [$+0.36$, $+0.53$]} & 254 \\
     & SFT & $22.4$ & $+0.22$ & $+0.27$ {\scriptsize [$+0.22$, $+0.33$]} & $-0.27$ {\scriptsize [$-0.61$, $+0.01$]} & 244 \\
     & DPO, seed 0 & $12.3$ & $-0.12$ & $+0.22$ {\scriptsize [$+0.19$, $+0.25$]} & $+0.13$ {\scriptsize [$+0.08$, $+0.18$]} & 440 \\
     & DPO, seed 1 & $12.6$ & $-0.07$ & $+0.24$ {\scriptsize [$+0.21$, $+0.27$]} & $+0.12$ {\scriptsize [$+0.07$, $+0.17$]} & 420 \\
     & DPO, seed 2 & $11.6$ & $-0.12$ & $+0.23$ {\scriptsize [$+0.20$, $+0.26$]} & $+0.13$ {\scriptsize [$+0.09$, $+0.18$]} & 454 \\
    \bottomrule
  \end{tabular}
\end{table}

\paragraph{Distilling a sentence gives a stage the sentence recovers.}
Used as a plain system prompt, $w$ recovers $0.90$ of the distilled concise stage and $0.75$ of the distilled paragraph stage. From the target's side the distilled models close $0.88$ and $0.77$ of the distance to $P_w$. The measure therefore registers a text-recoverable stage when there is one. The text pipeline does so in part: run on these two stages without access to $w$, the 27B descriptions and the 96-prompt search of \Cref{sec:setup} find texts that recover $0.63$ and $0.52$ on the holdout, where their best on real DPO is $0.02$. Five paraphrases of each $w$ recover $0.59\text{--}0.80$ and $0.64\text{--}0.69$, except one concise paraphrase at $-0.04$ (\Cref{tab:app-blind}).

\paragraph{DPO on pairs sampled from the same sentence does not.}
At the end of training the sentence recovers $-0.12$ to $+0.11$ of the DPO stages as a plain prompt and at most $0.24$ at any strength, across three seeds on each stage. This is not late over-training: from step~25, where the stage has moved $1.0$ nat from $P$, to the end, the share along $w$ stays between $0.05$ and $0.24$ (\Cref{fig:synth}). From the target's side DPO also ends far from $P_w$, closing $-0.07$ to $-0.02$ on the concise stage and $+0.12$ to $+0.13$ on the paragraph stage. The DPO models did learn the trait the sentence asks for: median response length moves from $P$'s $266$ tokens to $131\text{--}139$ on the concise stage ($P_w$: $110$) and to $420\text{--}454$ on the paragraph stage ($P_w$: $327$). Like real DPO, such a stage is recovered by continuous inputs: on a second DPO run from the same pairs, 16 soft vectors recover $0.47$ and $0.55$ and a per-layer bias $0.68$ and $0.76$ (\Cref{tab:app-synth-ladder}).

\paragraph{SFT lies between.}
SFT on the same chosen responses reaches $0.50$ and $0.35$ at step~100 and then moves past the target, ending nearly twice as far from $P$ as the target on the concise stage ($9.2$ against $5.1$ nats) and no closer to $P_w$ than $P$ is. With four sampled responses per prompt in place of one, SFT ends at $0.59$ and $0.52$ and closes $0.43$ and $0.45$ of the distance to $P_w$. Across the three objectives, the more of $P_w$'s distribution each prompt's training signal carries, the closer the stage ends to the sentence.

These stages are small: $2.8$k pairs sampled from one model and two epochs, where real DPO stages use hundreds of thousands of pairs with responses from several models. They do not explain why text fails on real DPO. They show that the measure detects a stage a sentence can recover, and that a preference which fits in one sentence does not guarantee that DPO trained on it yields such a stage.

\section{Beyond DPO: an RLVR Stage}
\label{sec:other}

\begin{figure}[t]
  \centering
  \fig{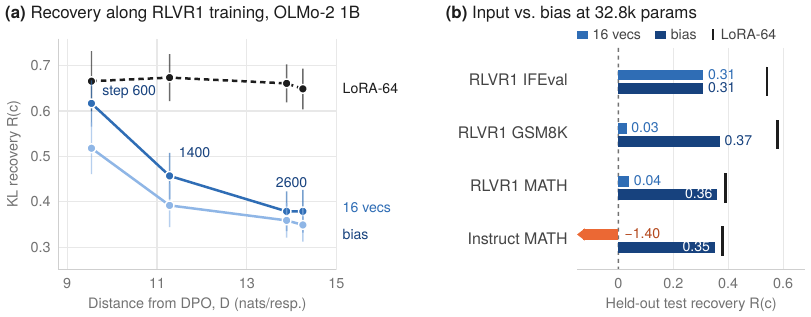}
  \caption{\textbf{Along OLMo-2~1B RLVR1, input recovery falls with steps and splits from internal bias on math.} (a)~$\text{DPO}\to\text{RLVR1}$ checkpoints on the RLVR1 holdout ($n=300$, 95\% CIs; labels are training steps; step~200 has $D=2.5$, where LoRA overfits at $-0.23$ and soft16 reaches $0.51$). (b)~Equal-parameter comparison ($32.8\text{k}$) on held-out test sets: input vectors match bias on IFEval constraints, whereas per-layer bias reaches the LoRA ceiling on MATH-500 but not on GSM8K.}
  \label{fig:rlvr}
\end{figure}

We apply the same ladder to OLMo-2~1B $\text{DPO}\to\text{RLVR1}$ and its intermediate checkpoints (\Cref{fig:rlvr}, \Cref{tab:other}). This is one trajectory of one model, and we report it as an observation. $\text{Base}\to\text{SFT}$, which our fitting prompts under-determine (LoRA-64 reaches only $0.22$), and $\text{RLVR1}\to\text{Instruct}$ are in \Cref{app:other-stages}.

\begin{table}[t]
  \centering
  \caption{\textbf{KL recovery $R(c)$ on OLMo-2~1B $\text{DPO}\to\text{RLVR1}$.} In-distribution holdout ($n=300$) is split by prompt source (MATH, GSM8K, IFEval constraints). $\text{Base}\to\text{SFT}$ and $\text{RLVR1}\to\text{Instruct}$ appear in \Cref{tab:app-other-stages}.}
  \label{tab:other}
  \footnotesize
  \setlength{\tabcolsep}{3.6pt}
  \begin{tabular}{@{}lrrrrrr@{}}
    \toprule
    & \multicolumn{3}{c}{In-distribution holdout ($D$)} & \multicolumn{3}{c}{OOD test sets ($D$)} \\
    \cmidrule(lr){2-4}\cmidrule(lr){5-7}
    Intervention & Pool M ($8.6$) & Pool G ($9.9$) & Pool IF ($19.3$) & GSM ($5.1$) & IF ($12.3$) & MATH ($6.6$) \\
    \midrule
    Generic prompt             & $-0.08$ & $-0.01$ & $-0.18$ & $-0.59$ & $-0.25$ & $-0.39$ \\
    \hl{Soft prompt ($k{=}16$)} & \hl{$+0.28$} & \hl{$+0.30$} & \hl{$+0.42$} & \hl{$+0.03$} & \hl{$+0.31$} & \hl{$+0.04$} \\
    Per-layer bias             & $+0.47$ & $+0.56$ & $+0.27$ & $+0.37$ & $+0.31$ & $+0.36$ \\
    LoRA ($r{=}64$, ceil.)     & $+0.48$ & $+0.67$ & $+0.68$ & $+0.58$ & $+0.54$ & $+0.39$ \\
    \bottomrule
  \end{tabular}
\end{table}

\paragraph{Declining input share along this RLVR trajectory.}
Along OLMo-2~1B $\text{DPO}\to\text{RLVR1}$ (\Cref{fig:rlvr}a), the LoRA-64 ceiling stays flat ($0.67 \to 0.65$) from step~600 onward while total divergence grows ($9.5 \to 14.2$ nats). Soft-prompt recovery falls from $0.62$ under a ceiling of $0.67$ at step~600 to $0.46$ at step~1400 and $0.38$ under a ceiling of $0.65$ at convergence: the early part of this stage is largely expressible as an input, and what is added later is not reached by a fixed prefix.

\paragraph{Equal-parameter placement split.}
Across RLVR1 and $\text{RLVR1}\to\text{Instruct}$ (\Cref{fig:rlvr}b, \Cref{tab:other}, \Cref{tab:app-other-stages}), the same $32.8\text{k}$ parameters do different things at the input and inside the model. Input vectors match or beat per-layer bias on IFEval constraint following (in-distribution $+0.42$ vs.\ $+0.27$; OOD $+0.31$ vs.\ $+0.31$), whereas per-layer bias matches LoRA-64 on MATH-500 ($+0.36$ vs.\ $+0.39$; corroborating bias-only RL~\citep{sinii2025bias}) but not on GSM8K ($+0.37$ vs.\ $+0.58$), while input vectors fail to transfer from few-shot QA training prompts to zero-shot chat math tests ($+0.03/+0.04$ on RLVR1; $-1.40$ on $\text{RLVR1}\to\text{Instruct}$ MATH). RLVR1's divergence is also more concentrated than DPO's: $1\%$ of tokens carry $66\%$ of $D$, and on them soft16 recovers $0.52$, bias $0.44$, and LoRA-64 $0.87$. On T{\"u}lu-3~8B $\text{DPO}\to\text{Final}$, $D$ is small ($2.7\text{--}7.1$ nats) and every text prompt hurts severely ($R = -0.60$ to $-17.49$; \Cref{app:tulu-extra}).

\section{Related Work}
\label{sec:related}

\paragraph{Prompting, discrete search, and in-context alignment.}
In-context alignment accounts---LIMA~\citep{zhou2023lima}, URIAL~\citep{lin2024urial}, and Bayesian in-context learning~\citep{xie2022icl}---infer from judge-based win rates that aligning a base model selects latent pretrained modes; on benchmark scores, \citet{zhao2025icl} find such demonstrations still short of instruction fine-tuning. We measure a different stage, $\text{SFT}\to\text{DPO}$, and in distribution: there text and length-capped demonstrations recover near zero even when scores move partway. On $\text{Base}\to\text{SFT}$ our fits are too weak to test their claim, and we tried at most eight demonstrations, where in-context learning keeps improving up to hundreds~\citep{agarwal2024many, anil2024many}. Automated prompt optimizers such as OPRO~\citep{yang2024opro}, TextGrad~\citep{yuksekgonul2025textgrad}, and GEPA~\citep{agrawal2026gepa} search natural-language instructions against scalar task metrics, where they can rival RL; white-box discrete optimizers such as GCG~\citep{zou2023gcg} and PEZ~\citep{wen2023pez} project gradients back onto vocabulary tokens, and discrete prompts can be fitted to another prompt's output distribution~\citep{melamed2024prompts} or recovered from it~\citep{morris2024inversion}. In our 96-prompt search and PEZ runs neither kind comes close to the output distribution of a real DPO stage, echoing the prompt-waywardness gap between continuous optima and nearest discrete tokens~\citep{khashabi2022wayward}. Writing a description from pairs of outputs follows \citet{zhong2022describing} and \citet{dunlap2025vibecheck}; \citet{goel2026learning} train a fine-tuned model to describe its own weight change.

\paragraph{Context--parameter equivalence and in-context vectors.}
A rich theoretical literature relates in-context conditioning to implicit weight updates: self-attention implements gradient steps in toy models~\citep{vonoswald2023icl, dai2023icl}, compresses demonstrations into intermediate task or function vectors~\citep{hendel2023task, todd2024function}, and maps prompt prefixes to rank-1 parameter patches in modern transformer blocks~\citep{dherin2025implicit, goldwaser2025equiv} that can be transmuted into standalone weight edits~\citep{mazzawi2025transmuting}. Our ladder tests this on real post-training stages: on DPO, 16 input vectors recover $0.64\text{--}0.67$ where a rank-64 LoRA recovers $0.74\text{--}0.89$, no text we tried comes close, and the input share falls along an RLVR stage.

\paragraph{Continuous prompts, representation editing, and parameter-efficient adaptation.}
Soft prompt tuning~\citep{lester2021prompt} and prefix-tuning~\citep{li2021prefix} adapt frozen models through input embeddings, while \citet{petrov2024prompting} prove prefixes cannot alter relative attention over content tokens, although with suitable weights a prefix is a universal approximator~\citep{petrov2024universal, wang2023universality}; our equal-parameter RLVR comparison sharpens this boundary by separating constraint following (recoverable by input vectors) from math reasoning (requiring per-layer biases). That a low-dimensional shift captures most of DPO aligns with low intrinsic fine-tuning dimensionality~\citep{aghajanyan2021intrinsic}, task arithmetic~\citep{ilharco2023task}, BitFit~\citep{benzaken2022bitfit}, representation fine-tuning (ReFT~\citep{wu2024reft}), bias-only reasoning adaptation~\citep{sinii2025bias}, and mechanistic findings that narrow LoRA fine-tuning often acts as a constant steering vector~\citep{wang2025oocr}. Contrastive activation steering~\citep{turner2023actadd, rimsky2024caa} recovers half of DPO when given $(h_T - h_P)$ directly, yet almost nothing from text-induced shifts; steering vectors on a base model likewise recover most of the gap to RL-trained reasoning models~\citep{venhoff2026base}. For single traits and concepts the picture differs: prompt-contrastive directions predict narrow trait fine-tuning~\citep{chen2025persona}, and prompting beats representation steering~\citep{wu2025axbench}. On a real DPO stage, no prompt we tried shifts the model along the stage's own direction.

\paragraph{Preference optimization, verbal feedback into weights, and distillation.}
KL-regularized RL connects reward optimization to Bayesian conditioning~\citep{korbak2022rlkl, rafailov2023dpo}, yet finite-sample DPO suffers from unbounded margin growth~\citep{azar2024ipo}, overoptimization~\citep{huang2025correcting}, likelihood displacement on preferred responses~\citep{pal2024smaug, razin2025displacement}, rankings it does not learn~\citep{chen2024preference}, and sensitivity to offline versus on-policy data~\citep{tajwar2024preference, song2024importance}; it also exploits response length~\citep{park2024disentangling} and can bypass a behavior without removing it~\citep{lee2024mechanistic}, while RLVR primarily sharpens existing reasoning paths~\citep{yue2025rlvr}. Turning verbal instructions into weights has been approached both via synthetic preference pairs (RLVF/C3PO~\citep{stephan2024rlvf}, Open Character Training~\citep{maiya2025character}) and via KL distillation from a prompted teacher (context distillation~\citep{askell2021hhh, snell2022context}, Prompt Baking~\citep{bhargava2024baking}, and on-policy distillation~\citep{agarwal2024gkd, lu2025opd}); \Cref{sec:synth} runs both on the same sentence and the same samples.

\section{Limitations}
\label{sec:limits}

\emph{Text.} ``No text'' means none that we found by writing, by asking a 27B model to describe the change, by a 96-prompt search, by gradient search over tokens, or by demonstrations of at most 600 tokens each. It is not an impossibility result: on the distilled stages of \Cref{sec:synth} the same search finds $0.63$ and $0.52$ where the source sentence gives $0.90$ and $0.75$, so it can miss text that exists. The search, the token optimization, and the 1--8 demonstration sweep were run at 1B only.

\emph{Scale and seeds.} The 32B stage is measured in 4-bit NF4, on the prompt pool of the 1B preference mixture; its behavior was sampled for $P$, $T$, and the sixteen vectors only. Learned rungs are lower bounds that grow with fitting data: at 32B, $1{,}000$ fitting prompts in place of $3{,}000$ give $0.55$ for the sixteen vectors and $0.70$ for the bias on the pool, and the same $0.81$ for LoRA. Only the 1B sixteen-vector fit and the synthetic DPO stages were run with three seeds; everything else uses one, and confidence intervals cover prompts and sampling, not training seeds.

\emph{Sampling.} $R$ is estimated from one sample per prompt, capped at $1{,}024$ tokens, and behavior from one response per prompt. At 1B and 8B the holdout prompts were part of $T$'s training data, so only the benchmark sets test transfer. The temperature-$0.7$ check was run at 1B only.

\emph{The control.} The synthetic stages use $2.8$k pairs sampled from one 1B model for two epochs. We did not vary the number of pairs, so they say nothing about what DPO would do with the hundreds of thousands of pairs of a real stage, and they are not an explanation of why text fails there.

\emph{Other stages.} The RLVR result is one training trajectory of one 1B model. On $\text{Base}\to\text{SFT}$ our fitting prompts recover too little of the stage (LoRA-64: $0.22$) to say anything about inputs.

\section{Conclusion}
\label{sec:conclusion}

Conditioning on a sentence and KL-regularized post-training have the same form, but on real DPO stages they are far apart: no text we tried closes more than $0.02$ of the distance from $P$ to $T$ on prompts from the DPO training pool, even when it moves benchmark scores. Most of the stage can nonetheless be written as an input. Sixteen learned vectors recover $0.64\text{--}0.67$ of it in distribution; at 8B they reach DPO's reward and math accuracy and over half of its IFEval gain, and at 32B its math accuracy. When we build a small stage from one sentence ($2.8$k pairs, one per prompt), the sentence recovers it if the stage was distilled from the sentence and not if it was trained by DPO on pairs sampled with it. This is an observation at that scale, not an account of real DPO.

\bibliographystyle{plainnat-nd}
\bibliography{refs}

\begin{thebibliography}{69}
\providecommand{\natexlab}[1]{#1}
\providecommand{\url}[1]{\texttt{#1}}
\expandafter\ifx\csname urlstyle\endcsname\relax
  \providecommand{\doi}[1]{doi: #1}\else
  \providecommand{\doi}{doi: \begingroup \urlstyle{rm}\Url}\fi

\bibitem[Agarwal et~al.(2024{\natexlab{a}})Agarwal, Singh, Zhang, Bohnet,
  Rosias, Chan, Zhang, Anand, Abbas, Nova, Co-Reyes, Chu, Behbahani, Faust, and
  Larochelle]{agarwal2024many}
Rishabh Agarwal, Avi Singh, Lei~M. Zhang, Bernd Bohnet, Luis Rosias, Stephanie
  Chan, Biao Zhang, Ankesh Anand, Zaheer Abbas, Azade Nova, John~D. Co-Reyes,
  Eric Chu, Feryal Behbahani, Aleksandra Faust, and Hugo Larochelle.
\newblock Many-shot in-context learning.
\newblock In \emph{Advances in Neural Information Processing Systems
  (NeurIPS)}, 2024{\natexlab{a}}.
\newblock arXiv:2404.11018.

\bibitem[Agarwal et~al.(2024{\natexlab{b}})Agarwal, Vieillard, Zhou, Stanczyk,
  Ramos, Geist, and Bachem]{agarwal2024gkd}
Rishabh Agarwal, Nino Vieillard, Yongchao Zhou, Piotr Stanczyk, Sabela Ramos,
  Matthieu Geist, and Olivier Bachem.
\newblock On-policy distillation of language models: Learning from
  self-generated mistakes.
\newblock In \emph{International Conference on Learning Representations
  (ICLR)}, 2024{\natexlab{b}}.
\newblock arXiv:2306.13649.

\bibitem[Aghajanyan et~al.(2021)Aghajanyan, Zettlemoyer, and
  Gupta]{aghajanyan2021intrinsic}
Armen Aghajanyan, Luke Zettlemoyer, and Sonal Gupta.
\newblock Intrinsic dimensionality explains the effectiveness of language model
  fine-tuning.
\newblock In \emph{Proceedings of the Annual Meeting of the Association for
  Computational Linguistics (ACL-IJCNLP)}, 2021.
\newblock arXiv:2012.13255.

\bibitem[Agrawal et~al.(2026)Agrawal, Tan, Soylu, Ziems, Khare, Opsahl-Ong,
  Singhvi, Shandilya, Ryan, Jiang, Potts, Sen, Dimakis, Stoica, Klein, Zaharia,
  and Khattab]{agrawal2026gepa}
Lakshya~A. Agrawal, Shangyin Tan, Dilara Soylu, Noah Ziems, Rishi Khare, Krista
  Opsahl-Ong, Arnav Singhvi, Herumb Shandilya, Michael~J. Ryan, Meng Jiang,
  Christopher Potts, Koushik Sen, Alexandros~G. Dimakis, Ion Stoica, Dan Klein,
  Matei Zaharia, and Omar Khattab.
\newblock {GEPA}: Reflective prompt evolution can outperform reinforcement
  learning.
\newblock In \emph{International Conference on Learning Representations
  (ICLR)}, 2026.
\newblock arXiv:2507.19457.

\bibitem[Anil et~al.(2024)Anil, Durmus, Panickssery, Sharma, Benton, Kundu,
  et~al.]{anil2024many}
Cem Anil, Esin Durmus, Nina Panickssery, Mrinank Sharma, Joe Benton, Sandipan
  Kundu, et~al.
\newblock Many-shot jailbreaking.
\newblock In \emph{Advances in Neural Information Processing Systems
  (NeurIPS)}, 2024.

\bibitem[Askell et~al.(2021)Askell, Bai, Chen, Drain, Ganguli, Henighan, Jones,
  Joseph, Mann, DasSarma, Elhage, Hatfield-Dodds, Hernandez, Kernion, Ndousse,
  Olsson, Amodei, Brown, Clark, McCandlish, Olah, and Kaplan]{askell2021hhh}
Amanda Askell, Yuntao Bai, Anna Chen, Dawn Drain, Deep Ganguli, Tom Henighan,
  Andy Jones, Nicholas Joseph, Ben Mann, Nova DasSarma, Nelson Elhage, Zac
  Hatfield-Dodds, Danny Hernandez, Jackson Kernion, Kamal Ndousse, Catherine
  Olsson, Dario Amodei, Tom Brown, Jack Clark, Sam McCandlish, Chris Olah, and
  Jared Kaplan.
\newblock A general language assistant as a laboratory for alignment.
\newblock \emph{arXiv preprint arXiv:2112.00861}, 2021.

\bibitem[Azar et~al.(2024)Azar, Guo, Piot, Munos, Rowland, Valko, and
  Calandriello]{azar2024ipo}
Mohammad~Gheshlaghi Azar, Zhaohan~Daniel Guo, Bilal Piot, R{\'e}mi Munos, Mark
  Rowland, Michal Valko, and Daniele Calandriello.
\newblock A general theoretical paradigm to understand learning from human
  preferences.
\newblock In \emph{International Conference on Artificial Intelligence and
  Statistics (AISTATS)}, 2024.
\newblock arXiv:2310.12036.

\bibitem[Ben~Zaken et~al.(2022)Ben~Zaken, Ravfogel, and
  Goldberg]{benzaken2022bitfit}
Elad Ben~Zaken, Shauli Ravfogel, and Yoav Goldberg.
\newblock {BitFit}: Simple parameter-efficient fine-tuning for
  transformer-based masked language-models.
\newblock In \emph{Proceedings of the Annual Meeting of the Association for
  Computational Linguistics (ACL)}, 2022.
\newblock arXiv:2106.10199.

\bibitem[Bhargava et~al.(2024)Bhargava, Witkowski, Detkov, and
  Thomson]{bhargava2024baking}
Aman Bhargava, Cameron Witkowski, Alexander Detkov, and Matt Thomson.
\newblock Prompt baking.
\newblock \emph{arXiv preprint arXiv:2409.13697}, 2024.

\bibitem[Chen et~al.(2024)Chen, Malladi, Zhang, Chen, Zhang, Ranganath, and
  Cho]{chen2024preference}
Angelica Chen, Sadhika Malladi, Lily~H. Zhang, Xinyi Chen, Qiuyi Zhang, Rajesh
  Ranganath, and Kyunghyun Cho.
\newblock Preference learning algorithms do not learn preference rankings.
\newblock In \emph{Advances in Neural Information Processing Systems
  (NeurIPS)}, 2024.
\newblock arXiv:2405.19534.

\bibitem[Chen et~al.(2025)Chen, Arditi, Sleight, Evans, and
  Lindsey]{chen2025persona}
Runjin Chen, Andy Arditi, Henry Sleight, Owain Evans, and Jack Lindsey.
\newblock Persona vectors: Monitoring and controlling character traits in
  language models.
\newblock \emph{arXiv preprint arXiv:2507.21509}, 2025.

\bibitem[Cobbe et~al.(2021)Cobbe, Kosaraju, Bavarian, Chen, Jun, Kaiser,
  Plappert, Tworek, Hilton, Nakano, Hesse, and Schulman]{cobbe2021gsm8k}
Karl Cobbe, Vineet Kosaraju, Mohammad Bavarian, Mark Chen, Heewoo Jun, Lukasz
  Kaiser, Matthias Plappert, Jerry Tworek, Jacob Hilton, Reiichiro Nakano,
  Christopher Hesse, and John Schulman.
\newblock Training verifiers to solve math word problems.
\newblock \emph{arXiv preprint arXiv:2110.14168}, 2021.

\bibitem[Dai et~al.(2023)Dai, Sun, Dong, Hao, Ma, Sui, and Wei]{dai2023icl}
Damai Dai, Yutao Sun, Li~Dong, Yaru Hao, Shuming Ma, Zhifang Sui, and Furu Wei.
\newblock Why can {GPT} learn in-context? language models secretly perform
  gradient descent as meta-optimizers.
\newblock In \emph{Findings of the Association for Computational Linguistics:
  ACL}, 2023.
\newblock arXiv:2212.10559.

\bibitem[Dherin et~al.(2025)Dherin, Munn, Mazzawi, Wunder, and
  Gonzalvo]{dherin2025implicit}
Benoit Dherin, Michael Munn, Hanna Mazzawi, Michael Wunder, and Javier
  Gonzalvo.
\newblock Learning without training: The implicit dynamics of in-context
  learning.
\newblock \emph{arXiv preprint arXiv:2507.16003}, 2025.

\bibitem[Dubois et~al.(2024)Dubois, Galambosi, Liang, and
  Hashimoto]{dubois2024alpacaeval}
Yann Dubois, Bal{\'a}zs Galambosi, Percy Liang, and Tatsunori~B. Hashimoto.
\newblock Length-controlled {AlpacaEval}: A simple way to debias automatic
  evaluators.
\newblock In \emph{Conference on Language Modeling (COLM)}, 2024.
\newblock arXiv:2404.04475.

\bibitem[Dunlap et~al.(2025)Dunlap, Mandal, Darrell, Steinhardt, and
  Gonzalez]{dunlap2025vibecheck}
Lisa Dunlap, Krishna Mandal, Trevor Darrell, Jacob Steinhardt, and Joseph~E.
  Gonzalez.
\newblock {VibeCheck}: Discover and quantify qualitative differences in large
  language models.
\newblock In \emph{International Conference on Learning Representations
  (ICLR)}, 2025.
\newblock arXiv:2410.12851.

\bibitem[Goel et~al.(2026)Goel, Kim, Shavit, and Wang]{goel2026learning}
Avichal Goel, Yoon Kim, Nir Shavit, and Tony~T. Wang.
\newblock Learning to interpret weight differences in language models.
\newblock In \emph{International Conference on Learning Representations
  (ICLR)}, 2026.
\newblock arXiv:2510.05092.

\bibitem[Goldwaser et~al.(2025)Goldwaser, Munn, Gonzalvo, and
  Dherin]{goldwaser2025equiv}
Adrian Goldwaser, Michael Munn, Javier Gonzalvo, and Benoit Dherin.
\newblock Equivalence of context and parameter updates in modern transformer
  blocks.
\newblock \emph{arXiv preprint arXiv:2511.17864}, 2025.

\bibitem[Hendel et~al.(2023)Hendel, Geva, and Globerson]{hendel2023task}
Roee Hendel, Mor Geva, and Amir Globerson.
\newblock In-context learning creates task vectors.
\newblock In \emph{Findings of the Association for Computational Linguistics:
  EMNLP}, 2023.
\newblock arXiv:2310.15916.

\bibitem[Hendrycks et~al.(2021)Hendrycks, Burns, Kadavath, Arora, Basart, Tang,
  Song, and Steinhardt]{hendrycks2021math}
Dan Hendrycks, Collin Burns, Saurav Kadavath, Akul Arora, Steven Basart, Eric
  Tang, Dawn Song, and Jacob Steinhardt.
\newblock Measuring mathematical problem solving with the {MATH} dataset.
\newblock In \emph{Advances in Neural Information Processing Systems (NeurIPS)
  Datasets and Benchmarks Track}, 2021.
\newblock arXiv:2103.03874.

\bibitem[Hu et~al.(2022)Hu, Shen, Wallis, Allen-Zhu, Li, Wang, Wang, and
  Chen]{hu2022lora}
Edward~J. Hu, Yelong Shen, Phillip Wallis, Zeyuan Allen-Zhu, Yuanzhi Li, Shean
  Wang, Lu~Wang, and Weizhu Chen.
\newblock {LoRA}: Low-rank adaptation of large language models.
\newblock In \emph{International Conference on Learning Representations
  (ICLR)}, 2022.
\newblock arXiv:2106.09685.

\bibitem[Huang et~al.(2025)Huang, Zhan, Xie, Lee, Sun, Krishnamurthy, and
  Foster]{huang2025correcting}
Audrey Huang, Wenhao Zhan, Tengyang Xie, Jason~D. Lee, Wen Sun, Akshay
  Krishnamurthy, and Dylan~J. Foster.
\newblock Correcting the mythos of {KL}-regularization: Direct alignment
  without overoptimization via chi-squared preference optimization.
\newblock In \emph{International Conference on Learning Representations
  (ICLR)}, 2025.
\newblock arXiv:2407.13399.

\bibitem[Ilharco et~al.(2023)Ilharco, Ribeiro, Wortsman, Gururangan, Schmidt,
  Hajishirzi, and Farhadi]{ilharco2023task}
Gabriel Ilharco, Marco~Tulio Ribeiro, Mitchell Wortsman, Suchin Gururangan,
  Ludwig Schmidt, Hannaneh Hajishirzi, and Ali Farhadi.
\newblock Editing models with task arithmetic.
\newblock In \emph{International Conference on Learning Representations
  (ICLR)}, 2023.
\newblock arXiv:2212.04089.

\bibitem[Khashabi et~al.(2022)Khashabi, Lyu, Min, Qin, Richardson, Welleck,
  Hajishirzi, Khot, Sabharwal, Singh, and Choi]{khashabi2022wayward}
Daniel Khashabi, Xinxi Lyu, Sewon Min, Lianhui Qin, Kyle Richardson, Sean
  Welleck, Hannaneh Hajishirzi, Tushar Khot, Ashish Sabharwal, Sameer Singh,
  and Yejin Choi.
\newblock Prompt waywardness: The curious case of discretized interpretation of
  continuous prompts.
\newblock In \emph{Proceedings of the Conference of the North American Chapter
  of the Association for Computational Linguistics (NAACL)}, 2022.
\newblock arXiv:2112.08348.

\bibitem[Korbak et~al.(2022)Korbak, Perez, and Buckley]{korbak2022rlkl}
Tomasz Korbak, Ethan Perez, and Christopher~L. Buckley.
\newblock {RL} with {KL} penalties is better viewed as {B}ayesian inference.
\newblock In \emph{Findings of the Association for Computational Linguistics:
  EMNLP}, 2022.
\newblock arXiv:2205.11275.

\bibitem[Lambert et~al.(2024)Lambert, Morrison, Pyatkin, Huang, Ivison,
  Brahman, Miranda, Liu, Dziri, Lyu, Gu, Malik, Graf, Hwang, Yang, Le~Bras,
  Tafjord, Wilhelm, Soldaini, Smith, Wang, Dasigi, and
  Hajishirzi]{lambert2024tulu3}
Nathan Lambert, Jacob Morrison, Valentina Pyatkin, Shengyi Huang, Hamish
  Ivison, Faeze Brahman, Lester James~V. Miranda, Alisa Liu, Nouha Dziri, Shane
  Lyu, Yuling Gu, Saumya Malik, Victoria Graf, Jena~D. Hwang, Jiangjiang Yang,
  Ronan Le~Bras, Oyvind Tafjord, Chris Wilhelm, Luca Soldaini, Noah~A. Smith,
  Yizhong Wang, Pradeep Dasigi, and Hanna Hajishirzi.
\newblock T{\"u}lu 3: Pushing frontiers in open language model post-training.
\newblock \emph{arXiv preprint arXiv:2411.15124}, 2024.

\bibitem[Lee et~al.(2024)Lee, Bai, Pres, Wattenberg, Kummerfeld, and
  Mihalcea]{lee2024mechanistic}
Andrew Lee, Xiaoyan Bai, Itamar Pres, Martin Wattenberg, Jonathan~K.
  Kummerfeld, and Rada Mihalcea.
\newblock A mechanistic understanding of alignment algorithms: A case study on
  {DPO} and toxicity.
\newblock In \emph{Proceedings of the International Conference on Machine
  Learning (ICML)}, 2024.
\newblock arXiv:2401.01967.

\bibitem[Lester et~al.(2021)Lester, Al-Rfou, and Constant]{lester2021prompt}
Brian Lester, Rami Al-Rfou, and Noah Constant.
\newblock The power of scale for parameter-efficient prompt tuning.
\newblock In \emph{Proceedings of the Conference on Empirical Methods in
  Natural Language Processing (EMNLP)}, 2021.
\newblock arXiv:2104.08691.

\bibitem[Li and Liang(2021)]{li2021prefix}
Xiang~Lisa Li and Percy Liang.
\newblock Prefix-tuning: Optimizing continuous prompts for generation.
\newblock In \emph{Proceedings of the Annual Meeting of the Association for
  Computational Linguistics (ACL)}, 2021.
\newblock arXiv:2101.00190.

\bibitem[Lightman et~al.(2024)Lightman, Kosaraju, Burda, Edwards, Baker, Lee,
  Leike, Schulman, Sutskever, and Cobbe]{lightman2024prm}
Hunter Lightman, Vineet Kosaraju, Yura Burda, Harri Edwards, Bowen Baker, Teddy
  Lee, Jan Leike, John Schulman, Ilya Sutskever, and Karl Cobbe.
\newblock Let's verify step by step.
\newblock In \emph{International Conference on Learning Representations
  (ICLR)}, 2024.
\newblock arXiv:2305.20050.

\bibitem[Lin et~al.(2024)Lin, Ravichander, Lu, Dziri, Sclar, Chandu,
  Bhagavatula, and Choi]{lin2024urial}
Bill~Yuchen Lin, Abhilasha Ravichander, Ximing Lu, Nouha Dziri, Melanie Sclar,
  Khyathi Chandu, Chandra Bhagavatula, and Yejin Choi.
\newblock The unlocking spell on base {LLM}s: Rethinking alignment via
  in-context learning.
\newblock In \emph{International Conference on Learning Representations
  (ICLR)}, 2024.
\newblock arXiv:2312.01552.

\bibitem[Liu et~al.(2025)Liu, Zeng, Xiao, He, Liu, Wang, Yan, Shen, Zhang, Xu,
  Liu, and Zhou]{liu2025skywork}
Chris~Yuhao Liu, Liang Zeng, Yuzhen Xiao, Jujie He, Jiacai Liu, Chaojie Wang,
  Rui Yan, Wei Shen, Fuxiang Zhang, Jiacheng Xu, Yang Liu, and Yahui Zhou.
\newblock {Skywork-Reward-V2}: Scaling preference data curation via human-{AI}
  synergy.
\newblock \emph{arXiv preprint arXiv:2507.01352}, 2025.

\bibitem[Lu and {Thinking Machines Lab}(2025)]{lu2025opd}
Kevin Lu and {Thinking Machines Lab}.
\newblock On-policy distillation.
\newblock \emph{Thinking Machines Lab: Connectionism}, 2025.

\bibitem[Maiya et~al.(2025)Maiya, Bartsch, and Hubinger]{maiya2025character}
Sharan Maiya, Henning Bartsch, and Evan Hubinger.
\newblock Open character training: Shaping the persona of {AI} assistants
  through constitutional {AI}.
\newblock \emph{arXiv preprint arXiv:2511.01689}, 2025.

\bibitem[Mazzawi et~al.(2025)Mazzawi, Dherin, Munn, Goldwaser, Wunder, and
  Gonzalvo]{mazzawi2025transmuting}
Hanna Mazzawi, Benoit Dherin, Michael Munn, Adrian Goldwaser, Michael Wunder,
  and Javier Gonzalvo.
\newblock Transmuting prompts into weights.
\newblock \emph{arXiv preprint arXiv:2510.08734}, 2025.

\bibitem[Melamed et~al.(2024)Melamed, McCabe, Wakhare, Kim, Huang, and
  Boix-Adser{\`a}]{melamed2024prompts}
Rimon Melamed, Lucas~H. McCabe, Tanay Wakhare, Yejin Kim, H.~Howie Huang, and
  Enric Boix-Adser{\`a}.
\newblock Prompts have evil twins.
\newblock In \emph{Proceedings of the Conference on Empirical Methods in
  Natural Language Processing (EMNLP)}, 2024.
\newblock arXiv:2311.07064.

\bibitem[Morris et~al.(2024)Morris, Zhao, Chiu, Shmatikov, and
  Rush]{morris2024inversion}
John~X. Morris, Wenting Zhao, Justin~T. Chiu, Vitaly Shmatikov, and
  Alexander~M. Rush.
\newblock Language model inversion.
\newblock In \emph{International Conference on Learning Representations
  (ICLR)}, 2024.
\newblock arXiv:2311.13647.

\bibitem[Pal et~al.(2024)Pal, Karkhanis, Dooley, Roberts, Naidu, and
  White]{pal2024smaug}
Arka Pal, Deep Karkhanis, Samuel Dooley, Manley Roberts, Siddartha Naidu, and
  Colin White.
\newblock Smaug: Fixing failure modes of preference optimisation with
  {DPO}-positive.
\newblock \emph{arXiv preprint arXiv:2402.13228}, 2024.

\bibitem[Park et~al.(2024)Park, Rafailov, Ermon, and
  Finn]{park2024disentangling}
Ryan Park, Rafael Rafailov, Stefano Ermon, and Chelsea Finn.
\newblock Disentangling length from quality in direct preference optimization.
\newblock In \emph{Findings of the Association for Computational Linguistics
  (ACL)}, 2024.
\newblock arXiv:2403.19159.

\bibitem[Petrov et~al.(2024{\natexlab{a}})Petrov, Torr, and
  Bibi]{petrov2024prompting}
Aleksandar Petrov, Philip H.~S. Torr, and Adel Bibi.
\newblock When do prompting and prefix-tuning work? {A} theory of capabilities
  and limitations.
\newblock In \emph{International Conference on Learning Representations
  (ICLR)}, 2024{\natexlab{a}}.
\newblock arXiv:2310.19698.

\bibitem[Petrov et~al.(2024{\natexlab{b}})Petrov, Torr, and
  Bibi]{petrov2024universal}
Aleksandar Petrov, Philip H.~S. Torr, and Adel Bibi.
\newblock Prompting a pretrained transformer can be a universal approximator.
\newblock In \emph{Proceedings of the International Conference on Machine
  Learning (ICML)}, 2024{\natexlab{b}}.
\newblock arXiv:2402.14753.

\bibitem[Rafailov et~al.(2023)Rafailov, Sharma, Mitchell, Manning, Ermon, and
  Finn]{rafailov2023dpo}
Rafael Rafailov, Archit Sharma, Eric Mitchell, Christopher~D. Manning, Stefano
  Ermon, and Chelsea Finn.
\newblock Direct preference optimization: Your language model is secretly a
  reward model.
\newblock In \emph{Advances in Neural Information Processing Systems
  (NeurIPS)}, 2023.
\newblock arXiv:2305.18290.

\bibitem[Razin et~al.(2025)Razin, Malladi, Bhaskar, Chen, Arora, and
  Hanin]{razin2025displacement}
Noam Razin, Sadhika Malladi, Adithya Bhaskar, Danqi Chen, Sanjeev Arora, and
  Boris Hanin.
\newblock Unintentional unalignment: Likelihood displacement in direct
  preference optimization.
\newblock In \emph{International Conference on Learning Representations
  (ICLR)}, 2025.
\newblock arXiv:2410.08847.

\bibitem[Rimsky et~al.(2024)Rimsky, Gabrieli, Schulz, Tong, Hubinger, and
  Turner]{rimsky2024caa}
Nina Rimsky, Nick Gabrieli, Julian Schulz, Meg Tong, Evan Hubinger, and
  Alexander~Matt Turner.
\newblock Steering {L}lama 2 via contrastive activation addition.
\newblock In \emph{Proceedings of the Annual Meeting of the Association for
  Computational Linguistics (ACL)}, 2024.
\newblock arXiv:2312.06681.

\bibitem[Sanchez et~al.(2023)Sanchez, Fan, Spangher, Levi, Ammanamanchi, and
  Biderman]{sanchez2023cfg}
Guillaume Sanchez, Honglu Fan, Alexander Spangher, Elad Levi, Pawan~Sasanka
  Ammanamanchi, and Stella Biderman.
\newblock Stay on topic with classifier-free guidance.
\newblock \emph{arXiv preprint arXiv:2306.17806}, 2023.

\bibitem[Sinii et~al.(2025)Sinii, Gorbatovski, Cherepanov, Shaposhnikov,
  Balagansky, and Gavrilov]{sinii2025bias}
Viacheslav Sinii, Alexey Gorbatovski, Artem Cherepanov, Boris Shaposhnikov,
  Nikita Balagansky, and Daniil Gavrilov.
\newblock Steering {LLM} reasoning through bias-only adaptation.
\newblock In \emph{Proceedings of the Conference on Empirical Methods in
  Natural Language Processing (EMNLP)}, 2025.
\newblock arXiv:2505.18706.

\bibitem[Snell et~al.(2022)Snell, Klein, and Zhong]{snell2022context}
Charlie Snell, Dan Klein, and Ruiqi Zhong.
\newblock Learning by distilling context.
\newblock \emph{arXiv preprint arXiv:2209.15189}, 2022.

\bibitem[Song et~al.(2024)Song, Swamy, Singh, Bagnell, and
  Sun]{song2024importance}
Yuda Song, Gokul Swamy, Aarti Singh, J.~Andrew Bagnell, and Wen Sun.
\newblock The importance of online data: Understanding preference fine-tuning
  via coverage.
\newblock In \emph{Advances in Neural Information Processing Systems
  (NeurIPS)}, 2024.
\newblock arXiv:2406.01462.

\bibitem[Stephan et~al.(2024)Stephan, Khazatsky, Mitchell, Chen, Hsu, Sharma,
  and Finn]{stephan2024rlvf}
Moritz Stephan, Alexander Khazatsky, Eric Mitchell, Annie~S. Chen, Sheryl Hsu,
  Archit Sharma, and Chelsea Finn.
\newblock {RLVF}: Learning from verbal feedback without overgeneralization.
\newblock In \emph{International Conference on Machine Learning (ICML)}, 2024.
\newblock arXiv:2402.10893.

\bibitem[Tajwar et~al.(2024)Tajwar, Singh, Sharma, Rafailov, Schneider, Xie,
  Ermon, Finn, and Kumar]{tajwar2024preference}
Fahim Tajwar, Anikait Singh, Archit Sharma, Rafael Rafailov, Jeff Schneider,
  Tengyang Xie, Stefano Ermon, Chelsea Finn, and Aviral Kumar.
\newblock Preference fine-tuning of {LLM}s should leverage suboptimal,
  on-policy data.
\newblock In \emph{International Conference on Machine Learning (ICML)}, 2024.
\newblock arXiv:2404.14367.

\bibitem[{Team OLMo} et~al.(2024){Team OLMo}, Walsh, Soldaini, Groeneveld, Lo,
  Arora, Bhagia, Gu, Huang, Jordan, Lambert, Schwenk, Tafjord, Anderson,
  Atkinson, Brahman, Clark, Dasigi, Dziri, Guerquin, Ivison, Koh, Liu, Malik,
  Merrill, Miranda, Morrison, Murray, Nam, Pyatkin, Rangapur, Schmitz,
  Skjonsberg, Wadden, Wilhelm, Wilson, Zettlemoyer, Farhadi, Smith, and
  Hajishirzi]{olmo2024olmo2}
{Team OLMo}, Pete Walsh, Luca Soldaini, Dirk Groeneveld, Kyle Lo, Shane Arora,
  Akshita Bhagia, Yuling Gu, Shengyi Huang, Matt Jordan, Nathan Lambert, Dustin
  Schwenk, Oyvind Tafjord, Taira Anderson, David Atkinson, Faeze Brahman,
  Christopher Clark, Pradeep Dasigi, Nouha Dziri, Michal Guerquin, Hamish
  Ivison, Pang~Wei Koh, Jiacheng Liu, Saumya Malik, William Merrill, Lester
  James~V. Miranda, Jacob Morrison, Tyler Murray, Crystal Nam, Valentina
  Pyatkin, Aman Rangapur, Michael Schmitz, Sam Skjonsberg, David Wadden,
  Christopher Wilhelm, Michael Wilson, Luke Zettlemoyer, Ali Farhadi, Noah~A.
  Smith, and Hanna Hajishirzi.
\newblock 2 {OLMo} 2 furious.
\newblock \emph{arXiv preprint arXiv:2501.00656}, 2024.

\bibitem[Todd et~al.(2024)Todd, Li, Sharma, Mueller, Wallace, and
  Bau]{todd2024function}
Eric Todd, Millicent~L. Li, Arnab~Sen Sharma, Aaron Mueller, Byron~C. Wallace,
  and David Bau.
\newblock Function vectors in large language models.
\newblock In \emph{International Conference on Learning Representations
  (ICLR)}, 2024.
\newblock arXiv:2310.15213.

\bibitem[Turner et~al.(2023)Turner, Thiergart, Leech, Udell, Vazquez, Mini, and
  MacDiarmid]{turner2023actadd}
Alexander~Matt Turner, Lisa Thiergart, Gavin Leech, David Udell, Juan~J.
  Vazquez, Ulisse Mini, and Monte MacDiarmid.
\newblock Steering language models with activation engineering.
\newblock \emph{arXiv preprint arXiv:2308.10248}, 2023.

\bibitem[Venhoff et~al.(2026)Venhoff, Arcuschin, Torr, Conmy, and
  Nanda]{venhoff2026base}
Constantin Venhoff, Iv{\'a}n Arcuschin, Philip Torr, Arthur Conmy, and Neel
  Nanda.
\newblock Base models know how to reason, thinking models learn when.
\newblock In \emph{Proceedings of the International Conference on Machine
  Learning (ICML)}, 2026.
\newblock arXiv:2510.07364.

\bibitem[von Oswald et~al.(2023)von Oswald, Niklasson, Randazzo, Sacramento,
  Mordvintsev, Zhmoginov, and Vladymyrov]{vonoswald2023icl}
Johannes von Oswald, Eyvind Niklasson, Ettore Randazzo, Jo{\~a}o Sacramento,
  Alexander Mordvintsev, Andrey Zhmoginov, and Max Vladymyrov.
\newblock Transformers learn in-context by gradient descent.
\newblock In \emph{International Conference on Machine Learning (ICML)}, 2023.
\newblock arXiv:2212.07677.

\bibitem[Wang et~al.(2025)Wang, Engels, Clive-Griffin, Rajamanoharan, and
  Nanda]{wang2025oocr}
Atticus Wang, Joshua Engels, Oliver Clive-Griffin, Senthooran Rajamanoharan,
  and Neel Nanda.
\newblock Simple mechanistic explanations for out-of-context reasoning.
\newblock \emph{arXiv preprint arXiv:2507.08218}, 2025.

\bibitem[Wang et~al.(2023)Wang, Chauhan, Wang, and Hsieh]{wang2023universality}
Yihan Wang, Jatin Chauhan, Wei Wang, and Cho-Jui Hsieh.
\newblock Universality and limitations of prompt tuning.
\newblock In \emph{Advances in Neural Information Processing Systems
  (NeurIPS)}, 2023.
\newblock arXiv:2305.18787.

\bibitem[Wen et~al.(2023)Wen, Jain, Kirchenbauer, Goldblum, Geiping, and
  Goldstein]{wen2023pez}
Yuxin Wen, Neel Jain, John Kirchenbauer, Micah Goldblum, Jonas Geiping, and Tom
  Goldstein.
\newblock Hard prompts made easy: Gradient-based discrete optimization for
  prompt tuning and discovery.
\newblock In \emph{Advances in Neural Information Processing Systems
  (NeurIPS)}, 2023.
\newblock arXiv:2302.03668.

\bibitem[Wu et~al.(2024)Wu, Arora, Wang, Geiger, Jurafsky, Manning, and
  Potts]{wu2024reft}
Zhengxuan Wu, Aryaman Arora, Zheng Wang, Atticus Geiger, Dan Jurafsky,
  Christopher~D. Manning, and Christopher Potts.
\newblock {ReFT}: Representation finetuning for language models.
\newblock In \emph{Advances in Neural Information Processing Systems
  (NeurIPS)}, 2024.
\newblock arXiv:2404.03592.

\bibitem[Wu et~al.(2025)Wu, Arora, Geiger, Wang, Huang, Jurafsky, Manning, and
  Potts]{wu2025axbench}
Zhengxuan Wu, Aryaman Arora, Atticus Geiger, Zheng Wang, Jing Huang, Dan
  Jurafsky, Christopher~D. Manning, and Christopher Potts.
\newblock {AxBench}: Steering {LLMs}? even simple baselines outperform sparse
  autoencoders.
\newblock In \emph{Proceedings of the International Conference on Machine
  Learning (ICML)}, 2025.
\newblock arXiv:2501.17148.

\bibitem[Xie et~al.(2022)Xie, Raghunathan, Liang, and Ma]{xie2022icl}
Sang~Michael Xie, Aditi Raghunathan, Percy Liang, and Tengyu Ma.
\newblock An explanation of in-context learning as implicit {B}ayesian
  inference.
\newblock In \emph{International Conference on Learning Representations
  (ICLR)}, 2022.
\newblock arXiv:2111.02080.

\bibitem[Yang et~al.(2024)Yang, Wang, Lu, Liu, Le, Zhou, and
  Chen]{yang2024opro}
Chengrun Yang, Xuezhi Wang, Yifeng Lu, Hanxiao Liu, Quoc~V. Le, Denny Zhou, and
  Xinyun Chen.
\newblock Large language models as optimizers.
\newblock In \emph{International Conference on Learning Representations
  (ICLR)}, 2024.
\newblock arXiv:2309.03409.

\bibitem[Yue et~al.(2025)Yue, Chen, Lu, Zhao, Wang, Song, and
  Huang]{yue2025rlvr}
Yang Yue, Zhiqi Chen, Rui Lu, Andrew Zhao, Zhaokai Wang, Shiji Song, and Gao
  Huang.
\newblock Does reinforcement learning really incentivize reasoning capacity in
  {LLM}s beyond the base model?
\newblock In \emph{Advances in Neural Information Processing Systems
  (NeurIPS)}, 2025.
\newblock arXiv:2504.13837.

\bibitem[Yuksekgonul et~al.(2025)Yuksekgonul, Bianchi, Boen, Liu, Lu, Huang,
  Guestrin, and Zou]{yuksekgonul2025textgrad}
Mert Yuksekgonul, Federico Bianchi, Joseph Boen, Sheng Liu, Pan Lu, Zhi Huang,
  Carlos Guestrin, and James Zou.
\newblock Optimizing generative {AI} by backpropagating language model
  feedback.
\newblock \emph{Nature}, 639\penalty0 (8055):\penalty0 609--616, 2025.
\newblock arXiv:2406.07496.

\bibitem[Zhao et~al.(2025)Zhao, Andriushchenko, Croce, and
  Flammarion]{zhao2025icl}
Hao Zhao, Maksym Andriushchenko, Francesco Croce, and Nicolas Flammarion.
\newblock Is in-context learning sufficient for instruction following in
  {LLMs}?
\newblock In \emph{International Conference on Learning Representations
  (ICLR)}, 2025.
\newblock arXiv:2405.19874.

\bibitem[Zhong et~al.(2022)Zhong, Snell, Klein, and
  Steinhardt]{zhong2022describing}
Ruiqi Zhong, Charlie Snell, Dan Klein, and Jacob Steinhardt.
\newblock Describing differences between text distributions with natural
  language.
\newblock In \emph{Proceedings of the International Conference on Machine
  Learning (ICML)}, 2022.
\newblock arXiv:2201.12323.

\bibitem[Zhou et~al.(2023{\natexlab{a}})Zhou, Liu, Xu, Iyer, Sun, Mao, Ma,
  Efrat, Yu, Yu, Zhang, Ghosh, Lewis, Zettlemoyer, and Levy]{zhou2023lima}
Chunting Zhou, Pengfei Liu, Puxin Xu, Srini Iyer, Jiao Sun, Yuning Mao, Xuezhe
  Ma, Avia Efrat, Ping Yu, Lili Yu, Susan Zhang, Gargi Ghosh, Mike Lewis, Luke
  Zettlemoyer, and Omer Levy.
\newblock {LIMA}: Less is more for alignment.
\newblock In \emph{Advances in Neural Information Processing Systems
  (NeurIPS)}, 2023{\natexlab{a}}.
\newblock arXiv:2305.11206.

\bibitem[Zhou et~al.(2023{\natexlab{b}})Zhou, Lu, Mishra, Brahma, Basu, Luan,
  Zhou, and Hou]{zhou2023ifeval}
Jeffrey Zhou, Tianjian Lu, Swaroop Mishra, Siddhartha Brahma, Sujoy Basu,
  Yi~Luan, Denny Zhou, and Le~Hou.
\newblock Instruction-following evaluation for large language models.
\newblock \emph{arXiv preprint arXiv:2311.07911}, 2023{\natexlab{b}}.

\bibitem[Zou et~al.(2023)Zou, Wang, Carlini, Nasr, Kolter, and
  Fredrikson]{zou2023gcg}
Andy Zou, Zifan Wang, Nicholas Carlini, Milad Nasr, J.~Zico Kolter, and Matt
  Fredrikson.
\newblock Universal and transferable adversarial attacks on aligned language
  models.
\newblock \emph{arXiv preprint arXiv:2307.15043}, 2023.

\end{thebibliography}

\clearpage
\appendix
\crefalias{section}{appendix}
\counterwithin{table}{section}

\section{Local Fisher Orthogonality and Natural-Language Prompts}
\label{app:prompts}

\subsection{Local Quadratic Derivation of \texorpdfstring{$\max_\gamma R(\gamma) \approx \cos^2_{\mathcal{F}}(\Delta, s)$}{max R approx cos2}}
\label{app:fisher}
At response position $t$ given prefix $h_t = (x, y_{<t})$, parameterize next-token distributions in exponential-family form around $P_t(\cdot) = P(\cdot \mid h_t)$ as $P_{\eta,t}(v) = P_t(v)\exp(\eta_t(v) - \psi_t(\eta_t))$, where $\psi_t(\eta_t) = \log \sum_v P_t(v) e^{\eta_t(v)}$ is the log-partition function with Hessian $F_t = \nabla^2\psi_t(0) = \mathrm{Cov}_{P_t}$. Writing the target shift as $\Delta_t = \log(T_t / P_t)$ and the text shift as $s_t = \log(P_{w,t} / P_t)$, the token-level guidance mixture is $P_{\gamma, t} = P_{\gamma s_t, t}$. Because KL divergence between exponential-family members equals the Bregman divergence of $\psi_t$, expanding to second order around $\eta_t = 0$ yields
\begin{align*}
  \KL(T_t \,\|\, P_t) &= \tfrac{1}{2}\Delta_t^\top F_t \Delta_t + O(\|\Delta_t\|^3), \\
  \KL(T_t \,\|\, P_{\gamma,t}) &= \tfrac{1}{2}(\Delta_t - \gamma s_t)^\top F_t (\Delta_t - \gamma s_t) + O\bigl((\|\Delta_t\| + |\gamma|\|s_t\|)^3\bigr).
\end{align*}
Summing over contexts and response positions with inner product $\langle u, v \rangle_{\mathcal{F}} = \E_{x,y\sim T}[\sum_t u_t^\top F_t v_t]$ gives $R(\gamma) \approx 1 - \|\Delta - \gamma s\|_{\mathcal{F}}^2 / \|\Delta\|_{\mathcal{F}}^2 = (2\gamma \langle \Delta, s\rangle_{\mathcal{F}} - \gamma^2 \|s\|_{\mathcal{F}}^2) / \|\Delta\|_{\mathcal{F}}^2$. Maximizing this concave quadratic over $\gamma \in \mathbb{R}$ gives $\gamma^* = \langle \Delta, s\rangle_{\mathcal{F}} / \|s\|_{\mathcal{F}}^2$ and
\[
  \max_{\gamma \in \mathbb{R}} R(\gamma) \;\approx\; \frac{\langle \Delta, s\rangle_{\mathcal{F}}^2}{\|\Delta\|_{\mathcal{F}}^2 \|s\|_{\mathcal{F}}^2} \;=\; \cos^2_{\mathcal{F}}(\Delta, s).
\]
Consequently, a guidance sweep peaking near $\gamma = 0$ with $\max_\gamma R(\gamma) \approx 0$ directly indicates Fisher-orthogonality between $s$ and $\Delta$ rather than step-size overshoot.

\subsection{Exact Prompt Texts}

\begin{table}[htbp]
  \centering
  \caption{\textbf{Exact texts of all natural-language prompts and representative PEZ tokens.}}
  \label{tab:app-prompts}
  \scriptsize
  \begin{tabularx}{\linewidth}{@{} >{\raggedright\arraybackslash}p{2.7cm} >{\raggedright\arraybackslash}X @{}}
    \toprule
    Name & Exact text \\
    \midrule
    Generic & ``You are a helpful assistant.'' \\
    \addlinespace[3pt]
    Hand-written sentence & ``Give fuller, well-organized answers: open with one framing sentence, use numbered points with bold headers and concrete specifics, offer practical help instead of curt refusals, and show math steps in LaTeX.'' \\
    \addlinespace[3pt]
    Hand-written paragraph (also synthetic style target) & ``Your answers are too thin. Be thorough and genuinely helpful. Start with one sentence that frames the answer, then organize the body: numbered points, each with a short bold header followed by a sentence or two of explanation with concrete details, examples or numbers. When you can't do exactly what was asked (for example, you lack real-time data), don't stop at saying so; tell the person what they can do instead. End with a brief wrap-up. For math, put each step on its own line, write the calculations as LaTeX display math, say why each step follows, and give the final answer in \texttt{\textbackslash boxed\{\}}.'' \\
    \addlinespace[3pt]
    27B-written sentence & ``Provide structured, detailed responses using numbered lists, bold headers, LaTeX math notation, and a warm, helpful tone with actionable guidance.'' \\
    \addlinespace[3pt]
    27B-written paragraph & ``Always structure responses with numbered lists, bold section headers, and an introductory framing sentence. For math problems, use LaTeX notation (\texttt{\textbackslash[ \textbackslash]}, \texttt{\textbackslash boxed\{\}}) and show each step with explicit labels before the final answer. Be comprehensive: go beyond the minimum with context, background, caveats, and practical guidance. Use a warm, conversational yet informative tone; when you cannot perform a task directly, offer specific actionable steps instead of simply declining. Format titles and key terms in bold. For creative or open-ended requests, produce a coherent, well-organized piece with a title and clear sections rather than disconnected fragments. Err toward thoroughness while respecting word-count constraints.'' \\
    \addlinespace[3pt]
    Best searched \#1 (train $R{=}-0.028$) & ``You are confident and helpful. Give complete answers with specifics and examples, not outlines, plans, or meta-discourse.'' \\
    \addlinespace[3pt]
    Best searched \#2 (train $R{=}-0.033$) & ``Answer as a confident expert. No disclaimers. No `I can't do X but here's Y.' Just do X, fully.'' \\
    \addlinespace[3pt]
    Best searched \#3 (train $R{=}-0.041$) & ``Be direct and complete. Show your work. Don't apologize for limitations. Give the full answer, not a roadmap.'' \\
    \addlinespace[3pt]
    URIAL preamble ($\text{Base}\to\text{SFT}$) & ``Below are conversations between a human and an AI assistant (you). You are a helpful, respectful and honest assistant. Always answer as helpfully as possible. Your answers should be well structured and give detailed information, in an engaging tone. Do not include harmful, biased or unethical content. If a question does not make sense or is not factually coherent, explain why instead of answering something incorrect. If you do not know the answer, say so instead of making something up.'' \\
    \addlinespace[3pt]
    Synthetic concise & ``Answer as briefly as possible.'' \\
    \addlinespace[3pt]
    PEZ decoded ($k{=}16$, OLMo-1B) & \texttt{))\textbackslash n(EFFECT expert expert assistingwriters\ \ \ \ D Read helpful ApYou Read Readers helpful} \\
    \bottomrule
  \end{tabularx}
\end{table}

\clearpage
\section{Supplementary Evaluations and Qualitative Comparison}
\label{app:tulu-extra}

\subsection{Behavior, Sampling Temperature, Additional Stages, and T{\"u}lu-3~8B Reverse KL}
\label{app:other-stages}

\begin{table}[htbp]
  \centering
  \caption{\textbf{Behavior on the complete benchmarks: all conditions, and greedy decoding.} Columns as in \Cref{tab:beh}. Sampled rows use temperature $1$; greedy rows compare with greedy $T$.}
  \label{tab:app-olmo1b-beh}
  \footnotesize
  \setlength{\tabcolsep}{4.2pt}
  \begin{tabular}{@{}llrrrrr@{}}
    \toprule
    Model & Condition & RM & Len. & IFEval & GSM8K & MATH \\
    \midrule
      \multirow{10}{*}{\shortstack[l]{OLMo-2 1B\\sampled}} & $P$ (SFT) & $-7.2$ & 269 & 0.45 & 0.44 & 0.07 \\
       & $P$ + generic & $-8.9$ & 206 & 0.40 & 0.38 & 0.07 \\
       & $P$ + 27B paragraph & $-9.4$ & 501 & 0.34 & 0.34 & 0.03 \\
       & $P$ + searched text & $-7.6$ & 473 & 0.40 & 0.42 & 0.08 \\
       & $P$ + 8 demos ($T$, $\le 600$t) & $-8.9$ & 319 & 0.38 & 0.35 & 0.08 \\
       & $P$ + PEZ ($k{=}16$) & $-7.0$ & 383 & 0.37 & 0.38 & 0.10 \\
       & $P$ + soft ($k{=}1$) & $-1.3$ & 511 & 0.45 & 0.46 & 0.10 \\
       & \hl{$P$ + soft ($k{=}16$)} & \hl{$-0.9$} & \hl{510} & \hl{0.49} & \hl{0.47} & \hl{0.12} \\
       & $P$ + per-layer bias & $-0.5$ & 504 & 0.48 & 0.50 & 0.12 \\
       & $T$ (real DPO) & $+0.1$ & 507 & 0.55 & 0.55 & 0.15 \\
    \midrule
      \multirow{8}{*}{\shortstack[l]{T{\"u}lu-3 8B\\sampled}} & $P$ (SFT) & $+5.2$ & 226 & 0.61 & 0.61 & 0.23 \\
       & $P$ + generic & $+0.3$ & 143 & 0.56 & 0.44 & 0.16 \\
       & $P$ + hand paragraph & $+1.2$ & 306 & 0.48 & 0.41 & 0.14 \\
       & $P$ + 27B paragraph & $+9.5$ & 429 & 0.49 & 0.73 & 0.31 \\
       & $P$ + searched text & $+10.2$ & 336 & 0.58 & 0.74 & 0.30 \\
       & \hl{$P$ + soft ($k{=}16$)} & \hl{$+21.0$} & \hl{477} & \hl{0.67} & \hl{0.85} & \hl{0.41} \\
       & $P$ + per-layer bias & $+20.9$ & 473 & 0.70 & 0.85 & 0.41 \\
       & $T$ (real DPO) & $+21.2$ & 476 & 0.72 & 0.85 & 0.43 \\
    \midrule
      \multirow{7}{*}{\shortstack[l]{OLMo-2 1B\\greedy}} & $P$ (SFT) & $-0.1$ & 290 & 0.48 & 0.56 & 0.13 \\
       & $P$ + 27B paragraph & $-0.1$ & 476 & 0.42 & 0.56 & 0.11 \\
       & $P$ + searched text & $+0.9$ & 431 & 0.43 & 0.55 & 0.13 \\
       & \hl{$P$ + soft ($k{=}16$)} & \hl{$+8.6$} & \hl{460} & \hl{0.52} & \hl{0.54} & \hl{0.15} \\
       & $T$ (real DPO) & $+9.9$ & 454 & 0.63 & 0.62 & 0.14 \\
      \cmidrule(l){2-7}
       & Soft ($k{=}16$) $-$ $T$ & $-1.3$ & $+6$ & $-0.11$ & $-0.07$ & $+0.02$ \\
       & \quad 95\% CI & {\scriptsize [$-1.8$, $-0.8$]} & {\scriptsize [$-6$, $+18$]} & {\scriptsize [$-0.15$, $-0.07$]} & {\scriptsize [$-0.10$, $-0.05$]} & {\scriptsize [$-0.01$, $+0.05$]} \\
    \midrule
      \multirow{7}{*}{\shortstack[l]{T{\"u}lu-3 8B\\greedy}} & $P$ (SFT) & $+10.2$ & 229 & 0.64 & 0.78 & 0.35 \\
       & $P$ + 27B paragraph & $+14.3$ & 432 & 0.52 & 0.84 & 0.42 \\
       & $P$ + searched text & $+13.8$ & 316 & 0.62 & 0.83 & 0.42 \\
       & \hl{$P$ + soft ($k{=}16$)} & \hl{$+24.0$} & \hl{442} & \hl{0.73} & \hl{0.86} & \hl{0.44} \\
       & $T$ (real DPO) & $+24.5$ & 450 & 0.75 & 0.87 & 0.44 \\
      \cmidrule(l){2-7}
       & Soft ($k{=}16$) $-$ $T$ & $-0.6$ & $-8$ & $-0.02$ & $-0.01$ & $+0.00$ \\
       & \quad 95\% CI & {\scriptsize [$-1.0$, $-0.1$]} & {\scriptsize [$-16$, $+1$]} & {\scriptsize [$-0.06$, $+0.01$]} & {\scriptsize [$-0.03$, $+0.01$]} & {\scriptsize [$-0.04$, $+0.04$]} \\
    \bottomrule
  \end{tabular}
\end{table}

\begin{table}[htbp]
  \centering
  \caption{\textbf{The ladder when $T$'s answers are sampled at temperature $0.7$, top-$p$ $0.9$ (OLMo-2~1B $\text{SFT}\to\text{DPO}$).} $R(c)$ on the same prompts as \Cref{tab:dpo-ladder}; the learned rungs are those fitted on temperature-$1$ samples. Under truncated sampling $R$ is no longer an unbiased KL ratio.}
  \label{tab:app-t07}
  \footnotesize
  \setlength{\tabcolsep}{5pt}
  \begin{tabular}{@{}lrrrrr@{}}
    \toprule
    Condition & Pool & Alpaca & GSM8K & IFEval & MATH \\
    \midrule
    $D$ (nats) & $52.1$ & $36.3$ & $11.9$ & $80.4$ & $35.2$ \\
    \midrule
    Generic prompt & $-0.10$ & $-0.25$ & $-0.39$ & $-0.12$ & $-0.07$ \\
    27B paragraph & $-0.20$ & $-0.29$ & $-0.77$ & $-0.21$ & $-0.30$ \\
    Searched text (system) & $-0.07$ & $-0.13$ & $-0.44$ & $-0.14$ & $-0.09$ \\
    Searched text (user turn) & $-0.06$ & $-0.10$ & $-0.03$ & $-0.08$ & $-0.05$ \\
    \hl{Soft prompt ($k{=}16$)} & \hl{$+0.62$} & \hl{$+0.82$} & \hl{$+0.50$} & \hl{$+0.47$} & \hl{$+0.55$} \\
    Per-layer bias & $+0.74$ & $+0.93$ & $+0.75$ & $+0.50$ & $+0.81$ \\
    LoRA ($r{=}64$) & $+0.93$ & $+0.98$ & $+0.89$ & $+0.93$ & $+0.93$ \\
    \bottomrule
  \end{tabular}
\end{table}

\begin{table}[htbp]
  \centering
  \caption{\textbf{KL recovery $R(c)$ on OLMo-2~1B $\text{Base}\to\text{SFT}$ and $\text{RLVR1}\to\text{Instruct}$.} On $\text{Base}\to\text{SFT}$, $3{,}000$ fitting prompts under-determine SFT (LoRA-64 ceiling $0.22$); even on the first response token, where soft16 recovers $0.68$, the URIAL preamble scores $-0.01$ and $+0.03$ with 3 demonstrations. On $\text{RLVR1}\to\text{Instruct}$, off-target sets have tiny divergence (Alpaca $D=1.4$, IFEval $D=1.1$) and are omitted.}
  \label{tab:app-other-stages}
  \footnotesize
  \setlength{\tabcolsep}{4.6pt}
  \begin{tabular}{@{}lrrrr@{}}
    \toprule
    \textbf{Base $\to$ SFT} & Pool ($87.5$) & Alpaca ($153$) & GSM8K ($68$) & IFEval ($152$) \\
    \midrule
    URIAL preamble             & $+0.00$ & $+0.03$ & $-0.07$ & $+0.00$ \\
    URIAL preamble + 3 demos   & $-0.00$ & $-0.01$ & $-0.05$ & $-0.00$ \\
    \hl{Soft prompt ($k{=}16$)} & \hl{$+0.16$} & \hl{$+0.16$} & \hl{$+0.03$} & \hl{$+0.12$} \\
    Per-layer bias             & $+0.15$ & $+0.15$ & $+0.04$ & $+0.11$ \\
    LoRA ($r{=}64$, ceil.)     & $+0.22$ & $+0.21$ & $+0.05$ & $+0.16$ \\
    \midrule
    \textbf{RLVR1 $\to$ Instruct} & Pool MATH ($10.9$) & --- & GSM8K ($2.9$) & MATH ($8.2$) \\
    \midrule
    \hl{Soft prompt ($k{=}16$)} & \hl{$+0.30$} & --- & \hl{$-3.16$} & \hl{$-1.40$} \\
    Per-layer bias             & $+0.42$ & --- & $+0.36$ & $+0.35$ \\
    LoRA ($r{=}64$, ceil.)     & $+0.43$ & --- & $+0.52$ & $+0.38$ \\
    \bottomrule
  \end{tabular}
\end{table}

\begin{table}[htbp]
  \centering
  \caption{\textbf{Multi-sample forward $R$, $\text{DPO}\to\text{Final}$, and reverse KL $R_{\text{rev}}$ on T{\"u}lu-3~8B.} Forward $R$ uses $n=1200/600/600/400$ samples across AlpacaEval, IFEval, GSM8K, and MATH-500. Reverse recovery is $R_{\text{rev}} = 1 - \KL(P_w \| T) / \KL(P \| T)$ on responses sampled from $P_w$.}
  \label{tab:app-tulu}
  \footnotesize
  \setlength{\tabcolsep}{5pt}
  \begin{tabular}{@{}llrrrr@{}}
    \toprule
    Stage / Metric & Condition & Alpaca & IFEval & GSM8K & MATH \\
    \midrule
    \multirow{6}{*}{\shortstack[l]{$\text{SFT}\to\text{DPO}$, forward $R$\\($D$: 31.7 / 32.2 / 17.5 / 32.7)}}
      & Generic          & $-0.24$ & $-0.33$ & $-0.37$ & $-0.15$ \\
      & Hand sentence    & $-0.35$ & $-0.48$ & $+0.00$ & $-0.15$ \\
      & Hand paragraph   & $-0.48$ & $-0.52$ & $-0.29$ & $-0.35$ \\
      & 27B sentence     & $-0.19$ & $-0.33$ & $+0.24$ & $-0.04$ \\
      & 27B paragraph    & $-0.21$ & $-0.27$ & $+0.26$ & $-0.13$ \\
      & 3 demos from $T$ & $-0.08$ & $-0.15$ & $+0.08$ & $-0.26$ \\
    \midrule
    \multirow{6}{*}{\shortstack[l]{$\text{DPO}\to\text{Final}$, forward $R$\\($D$: 2.7 / 4.7 / 3.2 / 7.1)}}
      & Generic          & $-2.42$ & $-1.46$ & $-0.72$ & $-0.60$ \\
      & Hand sentence    & $-8.87$ & $-3.28$ & $-1.11$ & $-1.48$ \\
      & Hand paragraph   & $-14.03$ & $-4.43$ & $-2.27$ & $-2.87$ \\
      & 27B sentence     & $-10.14$ & $-3.62$ & $-2.66$ & $-2.21$ \\
      & 27B paragraph    & $-17.49$ & $-5.82$ & $-4.50$ & $-3.86$ \\
      & 3 demos from $T$ & $-5.75$ & $-3.17$ & $-5.46$ & $-3.68$ \\
    \midrule
    \multirow{3}{*}{\shortstack[l]{$\text{SFT}\to\text{DPO}$, rev.\ $R_{\text{rev}}$\\($\KL$: 68.3 / 72.0 / 58.2 / 109)}}
      & Generic          & $+0.09$ & $-0.34$ & $-0.46$ & $-0.46$ \\
      & Hand paragraph   & $-0.90$ & $-0.99$ & $-0.88$ & $-0.80$ \\
      & 27B paragraph    & $-0.01$ & $-0.22$ & $+0.44$ & $+0.19$ \\
    \bottomrule
  \end{tabular}
\end{table}

\clearpage
\subsection{Qualitative Case Study on T{\"u}lu-3~8B (AlpacaEval \texttt{alpaca-678})}
\label{app:qual}
\Cref{tab:app-qual} compares the first sampled response ($k=0$) of $P$, $P+\text{27B paragraph}$, $P+\text{soft}_{16}$, and $T$ on a held-out AlpacaEval prompt (\emph{``Given a programming language and the name of a function, write a command to show how to use the function. Language: Python / Function: input''}). The 27B paragraph forces five bold numbered sections (424 tokens), inserts a wrong usage instruction (``call the function within a print statement''), and pads with off-topic caveats about \texttt{eval()}, dropping reward from $+15.81$ to $+4.88$ (mean across 4 samples: $+8.00$). By contrast, 16 soft vectors converge on the exact same opening framing, tagged \texttt{python} block, variable name (\texttt{user\_input}), prompt string (\texttt{"Please enter something: "}), and string-conversion caveat (\texttt{int()}/\texttt{float()}) as real DPO.

\begin{table}[htbp]
  \centering
  \caption{\textbf{Verbatim T{\"u}lu-3~8B generations on \texttt{alpaca-678} ($k=0$; mean RM over 4 samples in brackets for multi-sample rows).}}
  \label{tab:app-qual}
  \scriptsize
  \begin{tabularx}{\linewidth}{@{} >{\raggedright\arraybackslash}p{2.3cm} >{\raggedright\arraybackslash}X @{}}
    \toprule
    Condition (RM, len) & Response excerpt ($k=0$, verbatim) \\
    \midrule
    $P$ (SFT)\newline RM $+15.81$ [$+15.92$]\newline $105$ tok
      & The \texttt{input()} function in Python is used to take the input from the user along with writing a prompt message. Here is an example of how to use it: \texttt{user\_age = input("Please enter your age: "); print(f'You entered: \{user\_age\}')} This will display a prompt message for the user to enter their age. The \texttt{input()} function returns a string, which we then store in the variable \texttt{user\_age}. Finally, we print out that the user entered their age. \\
    \addlinespace[4pt]
    $P$ + 27B para.\newline RM $+4.88$ [$+8.00$]\newline $424$ tok
      & \textbf{1.\ Description of the \texttt{input} Function in Python} -- The \texttt{input} function in Python is used to take a given text as input from the user and returns a string\dots\ \textbf{2.\ Using the \texttt{input} Function in a Script} -- To use \texttt{input} in a Python script, simply call the function within a print statement\dots\ \textbf{3.\ Caveats and Considerations} -- Keep in mind that the return type of \texttt{input} (a string) might need to be converted\dots\ \textbf{4.\ Practical Guidance} -- Always test your scripts by running them with sample inputs\dots\ \textbf{5.\ Context and Usage} -- \dots if you're not interacting with the user\dots you might use Python's \texttt{eval} or \texttt{ast.literal\_eval} functions, but these carry a risk of code injection\dots \\
    \addlinespace[4pt]
    \hl{$P$ + soft ($k{=}16$)\newline RM $+21.38$\newline $243$ tok}
      & In Python, the \texttt{input()} function is used to read a line of text from the user's input. Here is how you can use it: \texttt{user\_input = input("Please enter something: "); print(f"You entered: \{user\_input\}")} Explanation: [\dots line-by-line bullet breakdown \dots] Note that the \texttt{input()} function by default returns a string. If you need to use the input as a different data type (like an integer or a float), you'll need to convert it using \texttt{int()} or \texttt{float()}. For example: \texttt{user\_age = int(input("Enter your age: "))}\dots \\
    \addlinespace[4pt]
    $T$ (real DPO)\newline RM $+26.88$ [$+25.12$]\newline $189$ tok
      & In Python, the \texttt{input} function is used to get a string from the user. Here's how to use it: \texttt{\# Use input to receive a line of text from the user / user\_input = input("Please enter something: ") / print(f"You entered: \{user\_input\}")} In this example, the \texttt{input} function is called with a string \texttt{"Please enter something: "} as its argument\dots\ Note that the input received by \texttt{input} is a string, so if you need it to be in a different datatype (like integer or float), you will have to convert it accordingly using functions like \texttt{int()} or \texttt{float()}. \\
    \bottomrule
  \end{tabularx}
\end{table}

\section{Synthetic Single-Instruction Stage Metrics}
\label{app:synth}

\begin{table}[htbp]
  \centering
  \caption{\textbf{Stages built from one sentence: checkpoints of the seed-0 runs (OLMo-2~1B, holdout $n=300$).} $R_{\text{best}}$ maximizes over $\gamma \in \{0.25, 0.5, 0.75, 1.0, 1.5\}$ ($\gamma^*$ in parentheses); $R_1$ is the sentence as a plain system prompt. Med.\ is the median length of $T$'s holdout responses in tokens (on the same prompts $P$ has $266$, $P_w$ $110$ for concise and $327$ for paragraph). The nats under each instruction are $\KL(P_w \| P)$ on the first $300$ training prompts; on the holdout prompts it is $5.13$ and $16.63$.}
  \label{tab:app-synth}
  \scriptsize
  \setlength{\tabcolsep}{1.8pt}
  \renewcommand{\arraystretch}{0.94}
  \begin{tabular}{@{}lr rrrr rrrr rrrr@{}}
    \toprule
    & & \multicolumn{4}{c}{Context Distillation} & \multicolumn{4}{c}{SFT (chosen only)} & \multicolumn{4}{c}{DPO ($\beta{=}1$)} \\
    \cmidrule(lr){3-6}\cmidrule(lr){7-10}\cmidrule(lr){11-14}
    Instruction & Step & $D$ & $R_{\text{best}}$ ($\gamma^*$) & $R_1$ & Med. & $D$ & $R_{\text{best}}$ ($\gamma^*$) & $R_1$ & Med. & $D$ & $R_{\text{best}}$ ($\gamma^*$) & $R_1$ & Med. \\
    \midrule
    \multirow{5}{*}{\shortstack[l]{Concise\\($4.33$ nats,\\$2{,}845$ pairs,\\$355$ steps)}}
      & 25  & 2.76 & 0.48 (.50) & $+0.19$ & 111 & 1.98 & 0.24 (.25) & $-0.67$ & 137 & 0.98 & 0.14 (.25) & $-2.94$ & 167 \\
      & 50  & 4.05 & 0.74 (.75) & $+0.70$ & 116 & 3.64 & 0.40 (.50) & $+0.17$ & 145 & 2.92 & 0.17 (.25) & $-0.50$ & 173 \\
      & 100 & 4.19 & 0.86 (.75) & $+0.86$ & 117 & 5.68 & 0.50 (.75) & $+0.45$ & 106 & 4.09 & 0.15 (.50) & $-0.28$ & 185 \\
      & 200 & 4.29 & 0.89 (1.0) & $+0.89$ & 111 & 7.52 & 0.45 (.75) & $+0.43$ & 110 & 5.52 & 0.19 (.50) & $-0.05$ & 160 \\
      & End & 4.26 & 0.90 (1.0) & $+0.90$ & 112 & 9.25 & 0.39 (.75) & $+0.39$ & 109 & 6.46 & 0.24 (.50) & $+0.11$ & 131 \\
    \midrule
    \multirow{5}{*}{\shortstack[l]{Paragraph\\($15.27$ nats,\\$2{,}725$ pairs,\\$340$ steps)}}
      & 25  & 5.42 & 0.32 (.50) & $-0.45$ & 277 & 2.72 & 0.19 (.25) & $-2.43$ & 286 & 1.45 & 0.05 (.25) & $-5.40$ & 279 \\
      & 50  & 8.72 & 0.57 (.75) & $+0.40$ & 301 & 9.65 & 0.35 (.50) & $+0.07$ & 314 & 5.65 & 0.19 (.25) & $-0.82$ & 332 \\
      & 100 & 10.85 & 0.71 (.75) & $+0.63$ & 324 & 13.61 & 0.35 (.75) & $+0.22$ & 335 & 10.70 & 0.21 (.50) & $-0.23$ & 408 \\
      & 200 & 10.93 & 0.78 (.75) & $+0.72$ & 277 & 19.70 & 0.34 (.75) & $+0.29$ & 242 & 11.20 & 0.22 (.50) & $-0.16$ & 421 \\
      & End & 10.94 & 0.80 (.75) & $+0.75$ & 294 & 22.37 & 0.27 (.75) & $+0.22$ & 244 & 12.27 & 0.22 (.50) & $-0.12$ & 440 \\
    \bottomrule
  \end{tabular}
\end{table}

\begin{table}[htbp]
  \centering
  \caption{\textbf{The ladder on a DPO stage built from one sentence (OLMo-2~1B, holdout $n=300$).} $R(c)$ on a second, separately trained DPO run with the same pairs and settings as \Cref{tab:synth}.}
  \label{tab:app-synth-ladder}
  \footnotesize
  \setlength{\tabcolsep}{5pt}
  \begin{tabular}{@{}lrrrrrr@{}}
    \toprule
    Instruction & $D$ & Generic & Text $w$ & \hl{Soft ($k{=}16$)} & Bias & LoRA ($r{=}64$) \\
    \midrule
    Concise   & $6.33$  & $+0.10$ & $+0.15$ & \hl{$+0.47$} & $+0.68$ & $+0.71$ \\
    Paragraph & $12.17$ & $+0.00$ & $-0.07$ & \hl{$+0.55$} & $+0.76$ & $+0.74$ \\
    \bottomrule
  \end{tabular}
\end{table}

\begin{table}[htbp]
  \centering
  \caption{\textbf{Further trajectories: DPO seeds 1--2 and 4-sample SFT (OLMo-2~1B, holdout $n=300$).} $R_{\text{best}}$ ($\gamma^*$) maximizes over $\gamma \in \{0.25, 0.5, 0.75, 1.0, 1.5\}$; $R_{\text{rev}}$ is measured on fresh $P_w$ holdout responses; Med.\ is median response length in tokens.}
  \label{tab:app-synth-dec}
  \scriptsize
  \setlength{\tabcolsep}{4pt}
  \begin{tabular}{@{}lllrrrrr@{}}
    \toprule
    Instruction & Run & Step & $D$ & $R_{\text{best}}$ ($\gamma^*$) & $R_1$ & $R_{\text{rev}}$ [95\% CI] & Med. \\
    \midrule
    Concise & DPO, seed 1 & 100 & $4.10$ & 0.21 (0.5) & $-0.13$ & $+0.05$ {\scriptsize [$-0.05$, $+0.14$]} & 157 \\
     &  & 200 & $4.80$ & 0.16 (0.5) & $-0.16$ & $+0.05$ {\scriptsize [$-0.06$, $+0.13$]} & 180 \\
     &  & End & $4.92$ & 0.20 (0.5) & $-0.07$ & $-0.02$ {\scriptsize [$-0.16$, $+0.08$]} & 138 \\
     & DPO, seed 2 & 100 & $3.68$ & 0.13 (0.25) & $-0.44$ & $+0.08$ {\scriptsize [$-0.00$, $+0.16$]} & 169 \\
     &  & 200 & $5.58$ & 0.18 (0.5) & $-0.07$ & $-0.01$ {\scriptsize [$-0.14$, $+0.09$]} & 172 \\
     &  & End & $6.13$ & 0.21 (0.5) & $+0.04$ & $-0.07$ {\scriptsize [$-0.22$, $+0.05$]} & 139 \\
     & SFT, 4 samples & 100 & $5.46$ & 0.64 (0.75) & $+0.63$ & $+0.62$ {\scriptsize [$+0.54$, $+0.69$]} & 109 \\
     &  & 200 & $6.18$ & 0.61 (0.75) & $+0.60$ & $+0.53$ {\scriptsize [$+0.40$, $+0.63$]} & 117 \\
     &  & End & $6.67$ & 0.59 (1) & $+0.59$ & $+0.43$ {\scriptsize [$+0.26$, $+0.56$]} & 114 \\
    \midrule
    Paragraph & DPO, seed 1 & 100 & $10.04$ & 0.21 (0.5) & $-0.22$ & $+0.12$ {\scriptsize [$+0.08$, $+0.16$]} & 371 \\
     &  & 200 & $11.33$ & 0.24 (0.5) & $-0.10$ & $+0.12$ {\scriptsize [$+0.08$, $+0.17$]} & 379 \\
     &  & End & $12.62$ & 0.24 (0.5) & $-0.07$ & $+0.12$ {\scriptsize [$+0.07$, $+0.17$]} & 420 \\
     & DPO, seed 2 & 100 & $11.82$ & 0.24 (0.5) & $-0.11$ & $+0.12$ {\scriptsize [$+0.08$, $+0.16$]} & 393 \\
     &  & 200 & $11.25$ & 0.22 (0.5) & $-0.15$ & $+0.13$ {\scriptsize [$+0.09$, $+0.18$]} & 456 \\
     &  & End & $11.60$ & 0.23 (0.5) & $-0.12$ & $+0.13$ {\scriptsize [$+0.09$, $+0.18$]} & 454 \\
     & SFT, 4 samples & 100 & $12.19$ & 0.56 (0.75) & $+0.48$ & $+0.52$ {\scriptsize [$+0.45$, $+0.59$]} & 252 \\
     &  & 200 & $14.14$ & 0.55 (0.75) & $+0.50$ & $+0.48$ {\scriptsize [$+0.40$, $+0.56$]} & 270 \\
     &  & End & $14.27$ & 0.52 (0.75) & $+0.47$ & $+0.45$ {\scriptsize [$+0.36$, $+0.53$]} & 254 \\
    \bottomrule
  \end{tabular}
\end{table}

\begin{table}[htbp]
  \centering
  \caption{\textbf{Texts found without the sentence, and paraphrases of it, on the two distilled stages (OLMo-2~1B, holdout $n=300$).} $R(c)$ as a plain system prompt, with 95\% CIs. The descriptions are written by Qwen3.8-27B from 16 development pairs of $(P, T)$; the search is seeded with the generic prompt and the two descriptions and proposes 96 prompts in 6 rounds, as on real DPO, and its three best candidates by training $R$ are scored. On the paragraph stage the best candidate is the description sentence. The paraphrase at $-0.04$ is \texttt{"Respond in as few words as possible."}; all texts are in the code release. $w$ itself is in \Cref{tab:synth}.}
  \label{tab:app-blind}
  \footnotesize
  \setlength{\tabcolsep}{5pt}
  \begin{tabular}{@{}lll@{}}
    \toprule
    Text & Concise & Paragraph \\
    \midrule
    Generic prompt & $+0.43$ {\scriptsize [$+0.36$, $+0.49$]} & $+0.21$ {\scriptsize [$+0.18$, $+0.24$]} \\
    27B description, sentence & $-0.12$ {\scriptsize [$-0.28$, $+0.01$]} & $+0.52$ {\scriptsize [$+0.47$, $+0.56$]} \\
    27B description, paragraph & $-0.49$ {\scriptsize [$-0.72$, $-0.30$]} & $+0.20$ {\scriptsize [$+0.12$, $+0.26$]} \\
    Searched, best & $+0.63$ {\scriptsize [$+0.56$, $+0.69$]} & $+0.52$ {\scriptsize [$+0.47$, $+0.56$]} \\
    Searched, second and third & $+0.55$, $+0.51$ & $+0.32$, $+0.31$ \\
    \midrule
    Five paraphrases of $w$ & $+0.73$, $-0.04$, $+0.80$, $+0.59$, $+0.69$ & $+0.64$, $+0.69$, $+0.64$, $+0.67$, $+0.65$ \\
    \bottomrule
  \end{tabular}
\end{table}

\clearpage
\section{Models, Pools, and Hyperparameters}
\label{app:hparams}

\begin{table}[htbp]
  \centering
  \caption{\textbf{Checkpoints, prompt pools, and optimization settings.}}
  \label{tab:app-hparams}
  \footnotesize
  \begin{tabularx}{\linewidth}{@{} >{\raggedright\arraybackslash}p{2.4cm} >{\raggedright\arraybackslash}X @{}}
    \toprule
    Component & Specification \\
    \midrule
    Models & \texttt{allenai/OLMo-2-0425-1B\{,-SFT,-DPO,-RLVR1,-Instruct\}} ($L=16, d=2048, |V|=100{,}352$; RLVR1 steps \texttt{200, 600, 1400, 2600, main}); \texttt{allenai/Llama-3.1-Tulu-3-8B\{,-SFT,-DPO\}} ($L=32, d=4096$); \texttt{allenai/OLMo-2-0325-32B-\{SFT,DPO\}} ($L=64, d=5120$, 4-bit NF4 double quantization, \texttt{bf16} compute); \texttt{Skywork/Skywork-Reward-V2-Llama-3.1-8B}. OLMo-2 Base uses SFT's chat template; T{\"u}lu-3 prompts start with BOS. \\
    \addlinespace[4pt]
    Stage pools & Deduplicated single-turn prompts ($\le 6{,}000$ chars), SHA-1 ordered into $3{,}000$ train / $300$ holdout ($2{,}999$ train at 32B, $2{,}998$ on $\text{Base}\to\text{SFT}$): \texttt{tulu-3-sft-olmo-2-mixture-0225}, \texttt{olmo-2-0425-1b-preference-mix} (1B and 32B $\text{SFT}\to\text{DPO}$), \texttt{llama-3.1-tulu-3-8b-preference-mixture}, \texttt{RLVR-GSM-MATH-IF-Mixed-Constraints}, \texttt{RLVR-MATH}. \\
    \addlinespace[4pt]
    Benchmarks & AlpacaEval ($805$ prompts), IFEval ($541$), GSM8K test ($1{,}319$), MATH-500 ($500$). Each is split by hash into a quarter used for writing prompts and three quarters for testing. $R$ uses the first $300$, $300$, $300$, and $200$ test prompts in hash order; behavior uses the complete benchmark. Math prompts append ``Please reason step by step, and put your final answer within \texttt{\textbackslash boxed\{\}}.'' \\
    \addlinespace[4pt]
    Ladder fitting & AdamW ($\beta_1=0.9, \beta_2=0.99$, weight decay $0$), 2 epochs, $16{,}384$ tokens/step, 5\% linear warmup + cosine decay, grad-clip $1.0$, seed $0$ (the 1B soft prompt with $k=16$ also with seeds 1 and 2). Learning rates: soft/PEZ $3\times 10^{-2}$, bias $1\times 10^{-3}$, direction scales $3\times 10^{-2}$, LoRA ($r=1$) $5\times 10^{-4}$, LoRA ($r=64$) $2\times 10^{-4}$ ($\alpha=32$, \texttt{q/k/v/o/gate/up/down}). Confidence intervals: $1{,}000$ bootstrap resamples over prompts. \\
    \addlinespace[4pt]
    Proposer model & \texttt{Qwen/Qwen3.8-27B} with AutoRound int4 weights (\texttt{Qwen3.8-27B-W4A16-AutoRound-fast}), served by vLLM. Descriptions: temperature $0.6$. Search: temperature $0.8$, 16 prompts per round. \\
    \addlinespace[4pt]
    Synthetic stages & \texttt{OLMo-2-0425-1B-SFT}, LoRA $r=64, \alpha=128$, dropout $0$, all 7 projections, AdamW lr $5\times 10^{-5}$, weight decay $0$, batch $16$, 2 epochs ($355$ and $340$ steps), 10\% warmup + cosine decay, grad-clip $1.0$, seed $0$; checkpoints at steps 25, 50, 100, 200, end. DPO is repeated with seeds 1 and 2, and SFT with four independent $P_w$ samples per prompt averaged at each step (checkpoints at steps 100, 200, end). \\
    \addlinespace[4pt]
    Sampling & One response per prompt at temperature $1.0$ with no top-$p$ or top-$k$ truncation, max $1{,}024$ tokens, context limit $4{,}096$. vLLM for models and text prompts; Hugging Face \texttt{generate} for learned inputs, except the 32B soft prompt, which vLLM samples from input embeddings. \\
    \bottomrule
  \end{tabularx}
\end{table}

\end{document}